\documentclass[11pt]{article}
\usepackage[margin=1in]{geometry}
\usepackage{amsmath,amssymb,amsthm}
\usepackage{graphicx}
\usepackage{booktabs}
\usepackage[numbers]{natbib}
\usepackage{hyperref}
\usepackage{xcolor}
\usepackage{enumitem}
\usepackage{underscore}
\usepackage{placeins}
\usepackage{array}
\usepackage{longtable}
\hypersetup{colorlinks=true,linkcolor=blue!50!black,citecolor=blue!50!black,urlcolor=blue!50!black,
  pdftitle={Relay or Counterweight? Downstream Responses to Hidden-Unit and Attention-Head Ablation},
  pdfauthor={Mohamed Abdessalem Bal}}
\newtheorem{proposition}{Proposition}

\theoremstyle{definition}
\newtheorem{definition}{Definition}
\theoremstyle{remark}

\title{Relay or Counterweight?\\[4pt]\large Downstream Responses to Hidden-Unit and Attention-Head Ablation}
\author{Mohamed Abdessalem Bal\\
  \normalsize Independent Researcher, Algiers, Algeria\\
  \normalsize \href{mailto:mohamed.bal@devupdz.com}{\texttt{mohamed.bal@devupdz.com}}\\[6pt]
  \normalsize Code and data: \url{https://github.com/mohamed-bal/relay-or-counterweight-paper}\\
  \normalsize Measurement library: \url{https://github.com/mohamed-bal/relay-counterweight}}
\date{}

\begin{document}
\maketitle

\begin{abstract}
How does training produce the coupling that ablation reveals as apparent self-repair? We report all 42 predictions from dated protocols frozen before testing, including 16 marked failed. For direct effect $d$ and downstream response $r$, squared-error compensation is $\kappa=-(2E[dr]+E[r^2])/E[d^2]$, giving $-3$ for a unit-gain relay. Opposition along $d$ can increase total squared displacement. In two-path networks, shared dropout and multiplicative Gaussian noise each gave 9/10 counterweights vs 0/10 (all relays) with independent draws. This contrast survived post hoc correction of relay-biased unit selection. A second preregistered study separated sharing, initialization and penalty. With a linear branch and no noise, penalizing summed sensitivities produced opposition (10/10). Adding a difference penalty reversed it at comparable fit (10/10). With shared noise, equalizing the initial split at fixed function favored cooperation (10/10 paired contrasts). The difference penalty also acted selectively with a nonlinear branch. With linear branches, shared noise gave weak opposition (7/10) and protection in 3/10 (exploratory). In our three-layer induction transformers without dropout, per-example opposition was concentrated in final LayerNorm. Whole-head dropout lowered block coupling detectably only with one mask shared by all readers. In dropout-free Pythia, blocks opposed ablation in induction at 160M and on both tasks at 410M and above (one run per larger size), often after an early relay. Opposition was present at 3\% dose at 410M and partly head-specific in induction. A direct denoising test failed in networks trained with shared noise. An unregistered Pythia-70M pilot found no selective opposition to training-like head perturbations and failed its final precision gate. We build on known first-order arguments and measure opposition separately from protection.
\end{abstract}

\section{Introduction}
Ablation is the default causal test in interpretability: remove a component, measure what changes, attribute the change to the component. Ablation measures a total intervention effect; reading it as the component's direct contribution requires accounting for downstream responses. In large language models downstream components do respond. When an attention layer is ablated, later layers change their contribution in a way that partly undoes the ablation \citep{mcgrath2023hydra}; part of that response is LayerNorm rescaling and part is carried by sparse sets of neurons \citep{rushing2024selfrepair}; backup heads that look inert in the intact model become important once a primary circuit is removed \citep{wang2023ioi,gong2026coax}. The most recent account reframes the whole phenomenon. Downstream directions respond to graded interventions on a core component along an approximately straight line whose slope is fixed before any ablation happens; most of the significant slopes are negative (52 of 68), so most of these downstream directions are \emph{counterweights} that already oppose the core in the clean model \citep{ahmad2026dose}. On this account, self-repair is not a reaction to damage. It is a standing coupling that damage reveals.

That reframing raises a question it does not answer: how does training produce counterweights? The coupling is present in base models as well as instruction-tuned ones \citep{ahmad2026dose}, it appears in models trained without dropout \citep{mcgrath2023hydra}, and dropout strengthens it in small language models without being necessary for it \citep{withinnoise2026trophic}. Each observation constrains the answer. None of them identifies which ingredient of training sets the sign of a coupling.

We take the question to settings small enough to change one training factor at a time and measure the sign of the coupling with a readout whose behaviour on known cases has been checked. Five findings organize the paper.

\paragraph{Shared noise on a layer reverses the sign.} In two-path networks, noise on a layer that reaches both of its readers during training turns the coupling between an ablated unit and its downstream path into a counterweight; the same noise drawn independently for each reader does not. Dropout and multiplicative Gaussian noise on the layer give counterweights in nearly every seed, additive noise in six of ten. Drawn once for both paths, dropout and multiplicative noise each give 9 of 10 counterweights; drawn independently for the direct and the downstream path, with the same law on the same layer and a similar clean error, they give none. Noise elsewhere, on the input, the targets or the downstream layer, leaves it a relay or makes it a stronger one. Deleting units is not needed: Gaussian noise with dropout's mean and variance \citep[Sec.~10]{srivastava2014dropout}, which never deletes anything, has the same effect, and label noise and ReLU sparsity, as tested, do not reproduce it. These rounds selected the ablated units by a rule that favours relays; a post hoc check with neutral selection keeps every one of these directions and the shared-versus-independent dissociation, and withdraws two weaker statements (Section~\ref{sec:selection}).

\paragraph{The sum penalty creates opposition, and the initial split selects it.} For a linear branch, shared noise penalizes only the summed sensitivity of the two paths; independent draws at the same marginal variance halve that penalty and add one on their difference. In a second preregistered study an analytic penalty on the sum produces opposition without any injected noise, an added penalty on the difference removes it at comparable fit, and equalizing the initial split between the paths at a fixed initial function makes shared-noise training cooperative in every seed, seven of the ten changing sign. Opposition is not protection: under shared noise the downstream path opposes the ablation along the damage in most seeds but reduces the squared output change in few (Section~\ref{sec:r29}).

\paragraph{In small transformers, the counterweight is mostly the normalization.} Trained without dropout, the per-example counterweight measured on attention heads is concentrated in the final LayerNorm. The downstream blocks shift the mean output, and their median correlation with the direct effect is near zero. Against no dropout, whole-head dropout lowers the block term and elementwise residual dropout shows no detectable change; we did not test the two dropout arms against each other. Whole-head dropout lowers the block term more when one mask reaches every reader of the head than when the direct readout and the later sublayers receive separate masks, and only the shared mask differs detectably from no dropout, as with independent draws in the two-path networks.

\paragraph{Depth and task diversity do not produce block counterweights at our scale.} In 7--9B instruction-tuned models renormalization accounts for at most 4.5\% of the recruitment of downstream directions \citep{ahmad2026dose}, an estimand different from ours. In our small models without dropout the per-example opposition is concentrated in the final normalization. Doubling depth and mixing three tasks moves our models the other way: deeper blocks become per-example relays, and the total coupling of 6-layer multi-task models is positive.

\paragraph{In Pythia, block counterweights appear with size and at small doses.} Measured with the same decomposition on public checkpoints trained without dropout, the downstream blocks are per-example counterweights on both tasks at 410M, and already at 160M on induction; within training they often follow an early relay phase. At 410M the opposition is already present for a perturbation of 3\% of the ablation, and the median slopes change little up to 30\% of it, which disfavors a purely quadratic response over this range. In induction the head's own perturbation is opposed more strongly than random perturbations of the same size injected at the same head; in indirect object identification (IOI) the comparison is inconclusive.

\paragraph{Contributions.}
\begin{enumerate}[leftmargin=*]
\item An exact identity for the compensation ratio, $\kappa=-(2E[dr]+E[r^2])/E[d^2]$, which places a unit-gain relay ($r=d$) at $\kappa=-3$ and shows how a small denominator destabilizes it under dropout; a bounded replacement $\rho=\mathrm{corr}(d,r)$, with an exact split of the response, and of its covariance with $d$, into normalization and block terms; calibration on constructed relays, counterweights and null pathways across ablation doses (Section~\ref{sec:readout}).
\item Preregistered controlled contrasts in two-path networks showing that a perturbation shared by the paths that read a layer reverses the coupling while the same noise drawn independently for each path does not, that deletion is not needed, and that label noise and ReLU sparsity, as tested, do not reproduce the shift, with an early relay phase in the plotted arms; and a disclosed post hoc correction of the unit-selection rule (Section~\ref{sec:mlp}).
\item A preregistered dissociation of the mechanism: penalty on the sum versus the difference of the paths' sensitivities, injected versus analytic noise, and the initial split at fixed function, with opposition $C$ and protection $K$ measured separately (Section~\ref{sec:r29}).
\item A decomposition in transformers trained from scratch showing that, without dropout, the per-example counterweight is concentrated in the final LayerNorm, and that whole-head dropout detectably lowers the block term when one mask reaches every reader, while elementwise residual dropout shows no detectable change (Section~\ref{sec:tfm}).
\item A first sweep for the source of learned counterweights (Section~\ref{sec:sweep}); a seed-replicated measurement of the per-example block coupling across Pythia sizes and training checkpoints, with a dose test of opposition at small perturbations and a matched random-perturbation control separating head-specific from generic opposition (Section~\ref{sec:pythia}); a denoising account with a preliminary test and a direct test that failed (Section~\ref{sec:denoise}), and a ledger of all 42 registered predictions, with their outcomes (Section~\ref{sec:negative}, Appendix~\ref{app:ledger}).
\end{enumerate}

\paragraph{What we do not claim.} Regressing the compensatory effect on the direct effect across contexts was introduced at the level of whole attention layers in Chinchilla-7B \citep[Fig.~7]{mcgrath2023hydra}, and the reversal of mean compensation in Pythia-410M IOI during training was reported by \citet{withinnoise2026trophic}; we apply the per-example coupling to single heads, with an exact split of the final normalization, across sizes, seeds and checkpoints. That dropout increases self-repair has been reported before \citep{withinnoise2026trophic}, and that dropout causes backup heads was proposed as a hypothesis \citep{wang2023ioi,chhabra2025neuroplasticity}. Training with corrupted hidden units \citep{judd1992unreliable} or noisy weights \citep{murray1992synaptic} was shown to make networks tolerant of later faults, noise at input, pre-activation and activation sites was analysed within one framework \citep{poole2014noise}, and Gaussian noise matched to dropout's mean and variance is due to \citet[Sec.~10]{srivastava2014dropout}. That training with noise on a layer penalizes the output's sensitivity to that layer is classical \citep{bishop1995noise,wager2013dropout}, and that the covariance of the dropout mask fully determines the equivalent deterministic penalty, including correlated masks, was shown by \citet[Lemma~10]{pal2020structured}; the cross term between two readers of one masked layer follows from it. Dropout training can produce negative weights even when the target is a plain sum of the inputs \citep{helmbold2017surprising}, and a ``natural dropout'' during training was proposed as an explanation of the Hydra effect \citep[p.~17]{mcgrath2023hydra}. Adjacent layers of large models partly cancel each other's contributions, a correction that emerges during pretraining \citep{patrawala2026correct}; it is a possible explanation for the generic opposition we measure against random perturbations in Pythia. To first order a perturbation $u$ of unit $i$ shared by both paths changes the output by $(a_i+g_i)u$, with $a_i$ the direct weight and $g_i$ the downstream sensitivity, and the penalty $(a_i+g_i)^2$ contains a cross term $2a_ig_i$ that rewards opposite signs; independent draws remove it. This argument predicts the direction of our results, including the independent-draw control, but it leaves the split between the paths free: any pair with the same sum pays the same shared-noise penalty. Which split training reaches, and whether the opposition protects the output, are what Section~\ref{sec:r29} measures. The argument does not give the magnitude of the effect, its non-monotone dependence on the dropout rate, the early relay phase, or why the counterweights of large models are not normalization.

\section{Background}
\label{sec:background}
\paragraph{Self-repair and backups.} \citet{mcgrath2023hydra} documented compensation by later attention layers in Chinchilla-7B and stressed that it occurs without any form of dropout. \citet{rushing2024selfrepair} estimated that about 30\% of direct-effect self-repair across several model families comes from LayerNorm rescaling, and identified sparse anti-erasure neurons as another contributor. Conditional co-ablation recovers backups by ranking components on the growth of their effect after a primary set is removed \citep{gong2026coax}. \citet{ahmad2026dose} measure the response of downstream directions to graded interventions $\lambda\in[-1,1]$ on a core component, find it approximately affine, $E_r(\lambda)=\mathrm{own}_r+\gamma_r\lambda$, and classify directions by the sign of $\gamma_r$: 52 of 68 significant directions across four models are counterweights and 16 are relays; renormalization accounts for at most 4.5\% of recruitment. In tabular foundation models, earlier reports of repair were traced to passive redundancy \citep{xiaohan2026tfm}. In small GPT-2-style models trained on TinyStories, measured self-repair was $0.36$ without dropout, $0.62$ with standard dropout and $0.67$ with DropHead at rate $0.1$ per sequence, and compensation in Pythia-410M was negative early in training and positive later \citep{withinnoise2026trophic}.

\paragraph{Noise in training.} Dropout was introduced to prevent co-adaptation \citep{hinton2012coadaptation,srivastava2014dropout}. To second order it is an adaptive quadratic penalty \citep{wager2013dropout}, and training with additive input noise is equivalent to Tikhonov regularization of the input--output Jacobian \citep{bishop1995noise}. Near a manifold of minimizers, dropout and label noise induce a slow drift along the manifold while ordinary minibatch noise does not \citep{shalova2026singular}. Self-ablation during training has been used to make transformers more interpretable, and is conceptually contrasted with dropout as promoting specialization rather than redundancy \citep{ferrao2025selfablating}.

\section{A readout for the sign of a downstream coupling}
\label{sec:readout}
\subsection{Direct effect and downstream response}
Let $y(x)$ be a scalar readout of a network on input $x$ and let $c$ be a component: a hidden unit, an attention head. We compute three forward passes.
\begin{itemize}[leftmargin=*]
\item $y_{\text{clean}}$: the unmodified network.
\item $y_{\text{frozen}}$: $c$ is replaced by a reference value (its mean over an independent sample), and every write downstream of $c$ is clamped to its value in the clean pass. In networks with a final normalization layer its statistics are also held at their clean values.
\item $y_{\text{full}}$: $c$ is replaced and everything downstream is recomputed.
\end{itemize}
\begin{definition}
The direct effect is $d=y_{\text{frozen}}-y_{\text{clean}}$ and the downstream response is $r=y_{\text{full}}-y_{\text{frozen}}$, both random variables over inputs.
\end{definition}
The total change is $d+r$. A downstream path that undoes the ablation has $r\approx-d$; one that propagates and amplifies it has $r$ aligned with $d$.

\subsection{Compensation in terms of second moments}
A natural summary is the fraction of the direct damage removed by the downstream response, $\kappa=1-E[(d+r)^2]/E[d^2]$.
\begin{proposition}
\label{prop:kappa}
For any $d,r$ with finite second moments and $E[d^2]>0$,
\[
\kappa=-\frac{2E[dr]+E[r^2]}{E[d^2]}.
\]
In particular $r=d$ gives $\kappa=-3$, $r=-d$ gives $\kappa=1$, $r=0$ gives $\kappa=0$, and $\kappa\le1$ with equality only when $r=-d$ almost surely.
\end{proposition}
The proof is one line (Appendix~\ref{app:proofs}). The ratio depends on the raw cross-moment $E[dr]$ and on both second moments, not on the covariance alone; at fixed second moments it is affine in $E[dr]$. A unit-gain relay $r=d$ gives $-3$, but so does $r=-3d$, so a value near $-3$ does not by itself identify a relay. With $E[d]=0$, $\kappa$ is the Nash--Sutcliffe efficiency of $-r$ as a prediction of $d$, whose decomposition into correlation, bias and variability terms is given by \citet{gupta2009nse}; that ratios dividing by small direct effects take extreme values was noted by \citet{rushing2024selfrepair}. Two consequences matter in practice. First, values of $\kappa$ near $-3$ do not indicate an amplification law; they are what a unit-gain relay produces by construction, and we observed exactly this concentration before deriving the identity. Second, $\kappa$ is a ratio whose denominator $E[d^2]$ is the direct importance of the component. Regularizers such as dropout can make every unit individually unimportant, and a small $E[d^2]$ destabilizes $\kappa$ whenever $r$ does not shrink with $d$. In our runs with dropout rates $0.3$ and $0.4$, $E[d^2]/\mathrm{Var}(y)$ fell to between $2\times10^{-4}$ and $4\times10^{-3}$, and $\kappa$ ranged from $-18$ to $-0.6$ across seeds of a single arm.

\subsection{A bounded readout and its decomposition}
We therefore use
\[
\rho=\mathrm{corr}(d,r)\in[-1,1],
\]
with $\rho<0$ a counterweight and $\rho>0$ a relay, and report the unnormalized coupling $c_{dr}=E[dr]/E[d^2]$ alongside it. The through-origin coefficient $c_{dr}$ depends on the relative scale of $r$ and $d$ and on their means, while $\rho$ centres and standardizes both; mean-ablation produces nonzero means, and $c_{dr}$ then includes a product of means that $\rho$ removes. We also report $c_j=E[d\,r_j]/E[d^2]$ and $\rho_j=\mathrm{corr}(d,r_j)$ for the parts $r_j$ of $r$ defined below. The correlation is undefined when either variance is zero; our code then returns $0$. This happens for the constructed null network of Section~\ref{sec:calibration}, where $r=0$ exactly, and at dose $0$, which enters no test; the two-path code also returns $0$ when $E[r^2]/E[d^2]<10^{-6}$, and such a unit counts as zero in $S$. This distinction turns out to be decisive in transformers (Section~\ref{sec:tfm}).

In networks with a final LayerNorm we compute a fourth pass, $y_{\text{ln}}$, identical to $y_{\text{frozen}}$ except that the final normalization statistics are recomputed. The response then splits exactly,
\[
r=\underbrace{(y_{\text{ln}}-y_{\text{frozen}})}_{r_{\text{LN}}}+\underbrace{(y_{\text{full}}-y_{\text{ln}})}_{r_{\text{blocks}}},
\]
into a part due to recomputing the final normalization statistics (rescaling and recentring) with the downstream writes frozen, and a part due to recomputing every downstream write, which includes the change in normalization those writes induce. The split is exact for $r$ and for $\mathrm{cov}(d,r)$. The correlations of the two parts do not add; when all variances are positive, $\rho=(\sigma_{\text{LN}}/\sigma_r)\rho_{\text{LN}}+(\sigma_{\text{blocks}}/\sigma_r)\rho_{\text{blocks}}$.

\subsection{Opposition and protection are different quantities}
\label{sec:ck}
When many components are ablated one at a time, we pool their effects. Write $A=\sum_iE[d_i^2]$, $B=\sum_iE[r_i^2]$ and $X=\sum_iE[d_ir_i]$ over components $i$ and inputs, and define
\[
C=\frac{-2X}{A+B}\in[-1,1],\qquad K=1-\frac{\sum_iE[(d_i+r_i)^2]}{A}=\frac{-2X-B}{A}.
\]
$C>0$ is \emph{opposition}: the response points against the direct effect. $K$ is the pooled version of $\kappa$ and measures \emph{protection}: $K>0$ means a smaller squared output change than with the downstream path frozen. With the regression gain $\eta=-X/A$ of $r$ on $-d$ and the relative response energy $q=B/A$,
\[
C=\frac{2\eta}{1+q},\qquad K=2\eta-q .
\]
A positive gain gives opposition, but protection needs $2\eta>q$, so $K>0$ implies $C>0$ and not conversely: a response that opposes the damage along $d$ but overshoots it, or adds energy in other directions ($q$ large), is a counterweight that does not protect. $r=-3d$, for instance, gives $C=0.6$ and $K=-3$. We use $C$ and $K$ in Section~\ref{sec:r29} and report both wherever both are available.

\subsection{Calibration}
\label{sec:calibration}
\begin{figure}[t]
\centering
\includegraphics[width=\linewidth]{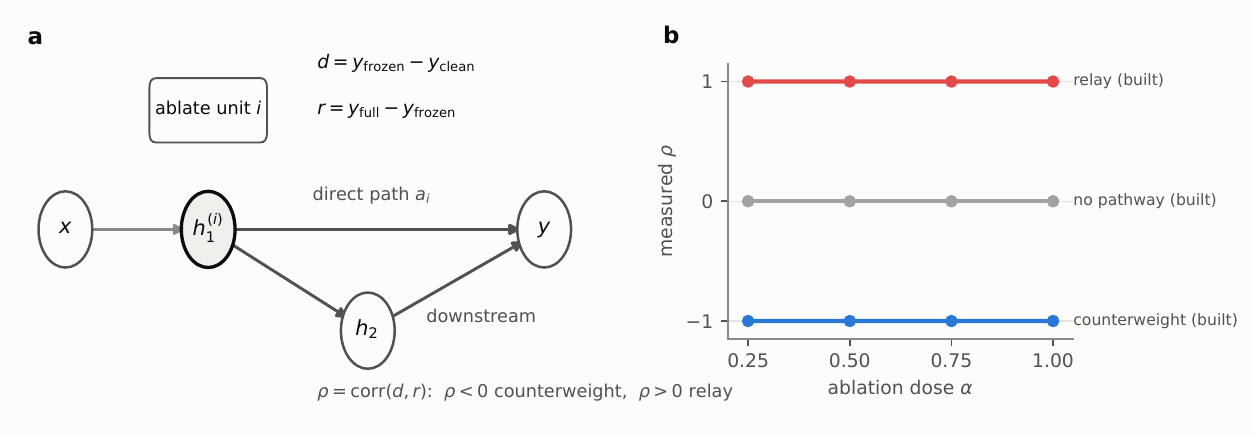}
\caption{(a) The ablation decomposition into a direct effect $d$ with downstream writes frozen and a downstream response $r$ when they are recomputed. (b) The readout on constructed networks across ablation doses. The null network has $r=0$ exactly; its $\rho$ is undefined and drawn at the conventional value $0$.}
\label{fig:instrument}
\end{figure}

We checked the readout on three constructed networks whose answer is known: a counterweight built so that $r=-d$, a relay built so that $r=d$, and a network in which no downstream path reads the ablated unit. At ablation doses $\alpha\in\{0.25,0.5,0.75,1\}$, where the unit is scaled by $1-\alpha$, the readout returned $-1.0000$ for the counterweight and $+1.0000$ for the relay at every dose, and the null network gave $r=0$ exactly, for which $\rho$ is undefined and reported as $0$ by the convention above (Table~\ref{tab:cal}, Figure~\ref{fig:instrument}b). This gate was rerun before every experiment that used the readout. In transformers we added a bookkeeping gate: a forward pass with the head replaced and all later writes clamped to their clean values must reproduce $y_{\text{ln}}$; the largest error over every measured head in every run was $7.6\times10^{-6}$.

\section{Protocol}
\label{sec:protocol}
Every confirmatory test followed a dated protocol file, frozen before the runs it governs, stating the arms, the number of seeds, the per-seed statistic, the hypotheses and their decision rules; protocols were not edited after the runs, except for dated deviation notes appended to them. The dates are recorded in a research registry released with the code; the protocols were not deposited with an external registry. Post hoc analyses (the selection check of Section~\ref{sec:selection} and the intermediate-dose summaries of Section~\ref{sec:pythia}) and the unregistered pilot of Section~\ref{sec:r30} are marked as such. Round codes (R12--R30) in the tables name these protocols. The unit of analysis is the seed: each seed is an independent triple of initialization, data order and noise draws, and we compare arms with two-sided Mann--Whitney tests on per-seed statistics unless a protocol specified a one-sided test. Components are selected on an independent batch from the one on which they are measured. Clean performance on clean targets is reported where the tables show it, and R29 applies a fit-comparability rule to its contrasts. When a development run was used to debug an instrument, it was excluded from the analysis and disclosed in the protocol. All runs on models we trained ourselves fit on two CPU cores and take about two hours in total; the measurements on public Pythia checkpoints (Section~\ref{sec:pythia}) ran in fp32 on one consumer GPU. For those checkpoints the unit is the training run, a protocol also fixed gates that exclude a run from confirmatory tests, and one-sided Wilcoxon signed-rank tests over runs were preregistered.

\section{Two-path networks: shared noise on a layer reverses the sign}
\label{sec:mlp}
\paragraph{Setup.} The network is $y=v_1^\top h_1+v_2^\top\tanh(W_2h_1)+c$ with $h_1=\tanh(W_1x)$, 16 units in each hidden layer and $x\in\mathbb{R}^8$. Its two paths from $h_1$ to $y$, one direct and one through $h_2$, make the downstream response of an $h_1$ ablation well defined. The target is a fixed random teacher with four tanh units. Training uses Adam (learning rate $3\times10^{-3}$), minibatches of 16 and 3200 steps. For each seed we mean-ablate each of the four $h_1$ units with the largest damage and average $\rho$ over them; we call this per-seed statistic $S$. In these preregistered rounds ``damage'' was the squared output change after downstream recomputation. Section~\ref{sec:selection} shows that this choice favours relays and reports the arms of Table~\ref{tab:selection} under neutral selection.

\paragraph{Confirmatory test.} Without noise the coupling is a relay in every seed (Table~\ref{tab:r12}); this baseline does not survive neutral unit selection, where it is close to zero (Section~\ref{sec:selection}). Dropout on $h_1$ makes it a counterweight in every seed (median $S=-0.52$ against $+0.69$; Mann--Whitney, one-sided $p=9\times10^{-5}$ as preregistered with the normal approximation and continuity correction, two-sided $p=1.8\times10^{-4}$ in the table; the exact one-sided value for complete separation of two groups of ten is $5.4\times10^{-6}$). Higher clean error alone does not produce it: label noise at half the target's standard deviation leaves the network a relay in every seed while fitting the clean target worse than dropout does (relative MSE $0.010$ against $0.004$).

\begin{table}[t]
\centering
\small
\begin{tabular}{lrcrrr}
\toprule
Arm & median $S$ & IQR & $S<0$ & clean rel.\ MSE & $p$ vs.\ control \\
\midrule
No noise & +0.69 & [+0.51, +0.81] & 0/10 & 0.0007 & -- \\
Dropout 0.2 on $h_1$ & -0.52 & [-0.62, -0.40] & 10/10 & 0.0043 & $1.8\times10^{-4}$ \\
Label noise $0.25\,\sigma_y$ & +0.62 & [+0.55, +0.73] & 0/10 & 0.0057 & 0.678 \\
Label noise $0.5\,\sigma_y$ & +0.68 & [+0.60, +0.75] & 0/10 & 0.0104 & 0.734 \\
\bottomrule
\end{tabular}
\caption{Confirmatory run (10 seeds per arm). $p$: two-sided Mann--Whitney against the no-noise arm.}
\label{tab:r12}
\end{table}

\begin{figure}[t]
\centering
\includegraphics[width=0.88\linewidth]{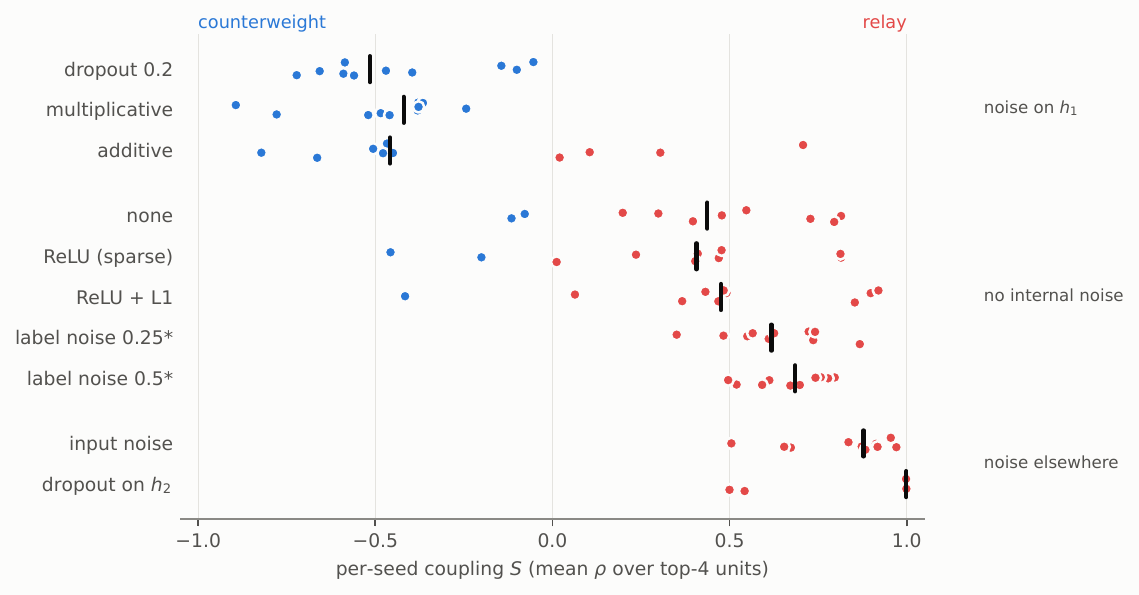}
\caption{Per-seed coupling $S$ by training arm in two-path networks. Black ticks are medians. Arms marked * come from the confirmatory run, which has its own no-noise control (Table~\ref{tab:r12}).}
\label{fig:locus}
\end{figure}

\paragraph{Mechanism.} With ten fresh seeds per arm we varied what the noise is and where it enters (Table~\ref{tab:r13}, Figure~\ref{fig:locus}). Multiplicative Gaussian noise $h_1\odot(1+0.5\varepsilon)$, which matches dropout at rate $0.2$ in mean and variance but never deletes a unit, produces counterweights in every seed ($p=1.8\times10^{-4}$). Additive noise on $h_1$ moves six seeds of ten and the median ($p=0.009$). Noise placed anywhere else pushes the other way: dropout on $h_2$ makes the coupling an almost perfect relay ($S=+1.00$ in every seed), and so does input noise ($+0.88$). ReLU units, which are silent on about half of the inputs, do not produce counterweights with or without an activation penalty, so endogenous absence is not a substitute for injected noise.

\paragraph{Shared or independent draws.} In the arms with noise on $h_1$, both paths read the same perturbed activation: the direct path read $v_1^\top(m\odot h_1)$ and the downstream path $\tanh(W_2(m\odot h_1))$. To separate noise on the layer from a perturbation shared by its readers, a further round with its protocol frozen in advance gave each path its own draw of the same law (Table~\ref{tab:r23}). With one draw for both paths, dropout and multiplicative noise produce counterweights in 9 of 10 seeds each; with independent draws, in none (every shared seed lies below every independent seed, one-sided $p=9\times10^{-5}$ in both families). The fit is similar: relative MSE $0.0051$ against $0.0040$ for dropout and $0.0039$ against $0.0036$ for multiplicative noise. Noise on the direct path alone gives a split outcome (four seeds near $-0.44$, six near $+0.44$), and noise on the downstream path alone moves the coupling to about zero (median $-0.02$, all seeds within $\pm0.3$); both are exploratory.

\begin{table}[t]
\centering
\small
\begin{tabular}{lrcrrr}
\toprule
Arm & median $S$ & IQR & $S<0$ & clean rel.\ MSE & $p$ vs.\ control \\
\midrule
No noise & +0.63 & [+0.32, +0.82] & 0/10 & 0.0007 & -- \\
Dropout, one mask for both paths & -0.44 & [-0.56, -0.29] & 9/10 & 0.0051 & $2.5\times10^{-4}$ \\
Dropout, independent masks & +0.47 & [+0.42, +0.54] & 0/10 & 0.0040 & 0.473 \\
Dropout on the direct path only & +0.42 & [-0.34, +0.44] & 4/10 & 0.0007 & 0.045 \\
Dropout on the downstream path only & -0.02 & [-0.08, +0.13] & 6/10 & 0.0013 & $7.7\times10^{-4}$ \\
Multiplicative, one draw for both paths & -0.29 & [-0.42, -0.05] & 9/10 & 0.0039 & $2.5\times10^{-4}$ \\
Multiplicative, independent draws & +0.49 & [+0.46, +0.58] & 0/10 & 0.0036 & 0.850 \\
\bottomrule
\end{tabular}
\caption{Shared versus independent noise draws for the two paths that read $h_1$ (10 fresh seeds per arm; protocol frozen before the run). $p$: two-sided Mann--Whitney against no noise. Shared against independent: Dropout: $9.1\times10^{-5}$ one-sided, verdict sharing necessary. Multiplicative: $9.1\times10^{-5}$ one-sided, verdict sharing necessary.}
\label{tab:r23}
\end{table}

\begin{table}[t]
\centering
\small
\begin{tabular}{lrcrrr}
\toprule
Arm & median $S$ & IQR & $S<0$ & clean rel.\ MSE & $p$ vs.\ control \\
\midrule
No noise & +0.44 & [+0.22, +0.68] & 2/10 & 0.0011 & -- \\
Dropout 0.2 on $h_1$ & -0.52 & [-0.59, -0.21] & 10/10 & 0.0054 & $4.4\times10^{-4}$ \\
Multiplicative on $h_1$ & -0.42 & [-0.51, -0.38] & 10/10 & 0.0042 & $1.8\times10^{-4}$ \\
Additive on $h_1$ & -0.46 & [-0.50, +0.08] & 6/10 & 0.0048 & 0.009 \\
Dropout 0.2 on $h_2$ & +1.00 & [+1.00, +1.00] & 0/10 & 0.0014 & 0.002 \\
Input noise & +0.88 & [+0.71, +0.92] & 0/10 & 0.0778 & 0.003 \\
ReLU $h_1$ & +0.41 & [+0.07, +0.48] & 2/10 & 0.0031 & 0.623 \\
ReLU $h_1$ + L1 & +0.48 & [+0.38, +0.76] & 1/10 & 0.0033 & 0.571 \\
\bottomrule
\end{tabular}
\caption{Mechanism run (10 seeds per arm, fresh seeds). $p$: two-sided Mann--Whitney against the no-noise arm.}
\label{tab:r13}
\end{table}

\begin{figure}[t]
\centering
\includegraphics[width=0.75\linewidth]{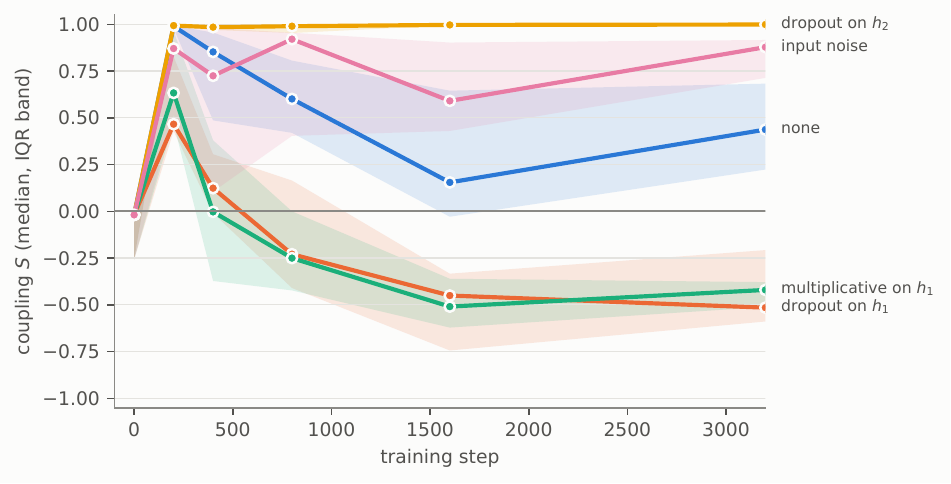}
\caption{Coupling $S$ during training in two-path networks; median and interquartile band over 10 seeds.}
\label{fig:traj}
\end{figure}

\paragraph{Dynamics.} Measuring $S$ at fixed steps during training, with the selection rule of these rounds, shows that the five arms plotted in Figure~\ref{fig:traj} have a positive median $S$ by step 200. The arms with noise on $h_1$ then turn into counterweights, between steps 200 and 1600. Without noise the coupling relaxes toward zero and returns partly toward a relay. Figure~\ref{fig:traj} does not include the independent-draw arms, which are relays at the end of training (Table~\ref{tab:r23}). In the plotted arms, under the original selection rule, a relay came first and a counterweight appeared later only with noise on the layer shared by its readers.

\paragraph{Correlated shared noise.} A further preregistered round asked whether a shared perturbation must also be independent across units. Rank-2 and rank-1 shared noise gave fewer counterweights than unit-specific noise (3/10 each against 10/10; $p=1.2\times10^{-4}$ and $6.6\times10^{-4}$), as predicted. This conclusion depends on the selection rule and is withdrawn as a general claim (Table~\ref{tab:selection}).

\subsection{Sensitivity to the unit-selection rule}
\label{sec:selection}
Selecting the units with the largest damage after downstream recomputation conditions on the outcome: a unit whose downstream path protects against its ablation lowers its own recomputed damage and is less likely to be selected, so the rule under-represents protected units and favours relays. (The caption of Table~\ref{tab:selection}, generated by the frozen script, says ``opposes''; ``protects'' is meant: opposition can also raise the recomputed damage, as $r=-3d$ does.) We found this after the rounds above had run. We retrained every network deterministically and recomputed $S$ with two outcome-independent rules: the four units with the largest frozen damage $E[d^2]$, and all sixteen units weighted by frozen damage (Table~\ref{tab:selection}; post hoc, not preregistered). Every direction listed in Table~\ref{tab:selection} survives: shared dropout, multiplicative and additive noise on $h_1$ give counterweights in 10/10 seeds under both neutral rules; independent draws, input noise, dropout on $h_2$ and weight noise on $W_2$ remain relays by their medians (input noise has one negative seed under rule (b)); weight noise on $W_1$ gives counterweights. Two statements do not survive. The no-noise baseline is near zero rather than a relay (7 and 3 of 10 seeds negative), and correlated shared noise gives counterweights as well (8--9 of 10 seeds), so the requirement of independence across units rests on the selection rule. Pythia rounds select heads by frozen damage and are not affected. The study of Section~\ref{sec:r29} uses all units with no selection.

\begin{table}[t]
\centering
\small
\begin{tabular}{lrrr}
\toprule
Arm & (a) by full damage & (b) by frozen damage & (c) all units, weighted \\
\midrule
No noise (R13) & +0.44 (2) & -0.14 (7) & +0.15 (3) \\
Dropout on $h_1$ (R13) & -0.52 (10) & -0.83 (10) & -0.74 (10) \\
Multiplicative noise on $h_1$ (R13) & -0.42 (10) & -0.80 (10) & -0.69 (10) \\
Additive noise on $h_1$ (R13) & -0.46 (6) & -0.68 (10) & -0.60 (10) \\
Input noise (R13) & +0.88 (0) & +0.56 (1) & +0.59 (0) \\
Dropout on $h_2$ (R13) & +1.00 (0) & +0.52 (0) & +0.88 (0) \\
Dropout, one draw for both paths (R23) & -0.44 (9) & -0.82 (10) & -0.71 (10) \\
Dropout, one draw per path (R23) & +0.47 (0) & +0.51 (0) & +0.46 (0) \\
Multiplicative, one draw (R23) & -0.29 (9) & -0.78 (10) & -0.66 (10) \\
Multiplicative, one draw per path (R23) & +0.49 (0) & +0.55 (0) & +0.50 (0) \\
Weight noise on $W_1$ (R25) & -0.26 (8) & -0.41 (10) & -0.40 (10) \\
Weight noise on $W_2$ (R25) & +0.77 (0) & +0.77 (0) & +0.80 (0) \\
Unit-specific noise (R26) & -0.48 (10) & -0.85 (10) & -0.71 (10) \\
Rank-2 shared noise (R26) & +0.34 (3) & -0.43 (9) & -0.18 (9) \\
Rank-1 shared noise (R26) & +0.29 (3) & -0.19 (8) & -0.24 (9) \\
\bottomrule
\end{tabular}
\caption{Sensitivity of the two-path coupling to the unit-selection rule (post hoc, not preregistered). Median per-seed $S$ over 10 deterministic retrainings of the original networks, with the number of negative seeds in parentheses. (a) is the rule used in the preregistered rounds: the four units with the largest damage after downstream recomputation. A unit whose downstream path opposes its ablation lowers its own damage under (a), so (a) favours relays. (b) selects the four units with the largest frozen damage $E[d^2]$; (c) averages all 16 units weighted by frozen damage.}
\label{tab:selection}
\end{table}

\section{What selects opposition: the sum penalty and the initial split}
\label{sec:r29}
The first-order argument of the introduction says that a shared perturbation prices the summed sensitivity of the two paths, and that independent draws also price their difference. It does not say which split of a given sum training reaches. We tested the pieces of that account separately, in a study whose protocol, code and decision rules were frozen, with their SHA-256 hashes entered in our registry, before any of its confirmatory seeds were trained.

\paragraph{The penalty.} Write the direct readout as $a^\top h$ and the branch as $B(h)=u^\top f(W_2h+b_2)$, with branch sensitivity $g=\nabla B(h)$; for a linear branch $g=W_2^\top u$. Let the two paths see multiplicative Gaussian perturbations $h\odot(1+\sigma\varepsilon)$ whose draws have correlation $\varrho$ across the paths, and put $Q_h(v)=\sigma^2\sum_ih_i^2v_i^2$, $t=a+g$ and $z=a-g$. For a linear branch, with zero-mean unit-variance perturbations independent across units and the branch bias absorbed in $c$, the expected loss is exactly
\[
\mathbb{E}[L\mid h,y]=(t^\top h+c-y)^2+\tfrac{1+\varrho}{2}\,Q_h(t)+\tfrac{1-\varrho}{2}\,Q_h(z).
\]
Shared noise ($\varrho=1$) prices only the sum $t$. The split is then a symmetry of the predictive loss, absent a parameter penalty: $a\to a+v$, $W_2\to W_2-uv^\top/\|u\|^2$ changes no prediction and no shared-noise loss. Independent draws ($\varrho=0$) pay half the sum penalty plus $Q_h(z)/2$, which at fixed $t$ prefers $z=0$: equal contributions of the two paths, a relay. The same expansion with a smooth nonlinear branch adds curvature terms of the same order, so for tanh it is a local account only. The deterministic penalty induced by a mask covariance is due to \citet[Lemma~10]{pal2020structured}; we use it to design the manipulations, not as a result.

\paragraph{Design.} The network, teacher, data and training length are those of Section~\ref{sec:mlp}, with AdamW \citep{loshchilov2019adamw} at learning rate $3\times10^{-3}$, $\sigma=0.5$, zero weight decay except where stated, and a linear or a tanh branch. Sixteen arms (Table~\ref{tab:r29arms}) separate the ingredients:
\begin{itemize}[leftmargin=*]
\item clean, shared and independent noise; independent noise at $\sigma\sqrt2$, which matches the expected sum coefficient of shared noise;
\item shared noise after equalizing the initial split, $a=g$, at a fixed initial function;
\item shared noise plus an analytic penalty on the difference ($Q_-=\mathbb{E}\,Q_h(a-g)$) or on the sum ($Q_+$);
\item clean training with $Q_+$, or with $Q_++Q_-$, with no injected noise at all;
\item shared noise with weight decay 1 on both readouts, as a descriptive benchmark.
\end{itemize}
Shared arms consume an identical noise stream. We ablate all sixteen units of $h_1$, with no selection, and report $C$ and $K$ of Section~\ref{sec:ck} together with the sensitivity energies $T=\mathbb{E}\,Q_h(t)/\sigma^2$ and $D=\mathbb{E}\,Q_h(z)/\sigma^2$. The confirmatory seeds 20--29 had never been trained. Before freezing, our implementation reproduced, to four decimals, the medians of an independent implementation for the shared arms on other seeds. A design pilot on a further fresh block (seeds 400--409) gave the same outcomes for H29.1--H29.2d. In that pilot the comparison $L$ below never fired between two runs of the same arm with different noise streams (0 of 60 comparisons).

\paragraph{Decision rule.} Let $L(X,Y)$ mean $C_X-C_Y>0.10$ and $C_Y<-0.10$ in the same seed, so that the comparison arm must actively cooperate. Each row of Table~\ref{tab:r29rows} counts the seeds that satisfy the whole row: 9--10 supported, 6--8 intermediate, 0--5 not supported. The full per-seed conditions are: H29.1, $L(S,I)\wedge L(S,J)$; H29.2a, $L(P,B)\wedge D_B<D_P/2$; H29.2b, $L(S,E)\wedge D_E<D_S\wedge T_S>0\wedge|T_E/T_S-1|\le0.2$; H29.2c, $L(S,G)\wedge L(U,G)\wedge C_U>C_S-0.10\wedge D_G<D_S/2$ with a linear branch; H29.2d, the same with a tanh branch; H29.3, $C_S>0\wedge S_{\mathrm{w}}<0$; H29.4, $K_S>0$. Here $S_{\mathrm{w}}=\sum_iF_i\rho_i/\sum_iF_i$, with frozen damage $F_i=E[(a_i(m_i-h_i))^2]$ on the selector points and $m$ the selector mean; $\rho_i$ is the correlation of $d_i$ and $r_i$ for a tanh branch, and $\mathrm{sign}(a_i(W_2^\top u)_i)$ for a linear branch, set to $0$ when $|(W_2^\top u)_i|<10^{-3}|a_i|$. Decision inputs are rounded to 12 decimals and a tie fails. The rows are tested in a fixed order; testing continues only after a supported row, and the first row that is not supported (intermediate or not supported) is the last confirmatory verdict. A supported row is called fit-comparable only if at least nine seeds also have held-out fits within 0.01 of each other for every compared pair.

\begin{table}[t]
\centering
\small
\begin{tabular}{llrrrrr}
\toprule
Branch & Arm & $C$ & $C>0$ & $K$ & $K>0$ & Fit \\
\midrule
linear & Clean & -0.63 & 0/10 & -3.98 & 0/10 & 0.0016 \\
linear & Shared noise (S) & +0.11 & 7/10 & -0.09 & 3/10 & 0.0186 \\
linear & Independent draws (I) & -0.98 & 0/10 & -2.68 & 0/10 & 0.0128 \\
linear & Independent, $\sigma\sqrt2$ (J) & -0.97 & 0/10 & -2.68 & 0/10 & 0.0222 \\
linear & Shared, equal initial split (E) & -0.30 & 0/10 & -0.36 & 0/10 & 0.0179 \\
linear & Shared $+\,Q_-$ (G) & -1.00 & 0/10 & -2.88 & 0/10 & 0.0193 \\
linear & Shared $+\,Q_+$ (U) & +0.26 & 10/10 & -0.01 & 4/10 & 0.0275 \\
linear & Clean $+\,Q_+$ (P) & +0.28 & 10/10 & -0.03 & 4/10 & 0.0123 \\
linear & Clean $+\,Q_+ + Q_-$ (B) & -1.00 & 0/10 & -2.96 & 0/10 & 0.0121 \\
linear & Shared, weight decay 1 (W) & -0.94 & 0/10 & -1.92 & 0/10 & 0.0185 \\
tanh & Clean & -0.21 & 1/10 & -2.23 & 0/10 & 0.0009 \\
tanh & Shared noise (S) & +0.60 & 10/10 & -0.31 & 4/10 & 0.0038 \\
tanh & Independent draws (I) & -0.32 & 0/10 & -7.83 & 0/10 & 0.0035 \\
tanh & Shared $+\,Q_-$ (G) & -0.27 & 0/10 & -12.41 & 0/10 & 0.0051 \\
tanh & Shared $+\,Q_+$ (U) & +0.63 & 10/10 & -0.03 & 5/10 & 0.0054 \\
tanh & Shared, weight decay 1 (W) & -0.68 & 0/10 & -3.09 & 0/10 & 0.0053 \\
\bottomrule
\end{tabular}
\caption{Opposition $C$ and protection $K$ by training arm (R29, seeds 20--29, protocol frozen before the run; medians over seeds; all 16 units, no selection). $C>0$ is opposition, $K>0$ is less squared output displacement than with the downstream path frozen. Fit is held-out relative MSE. $Q_\pm=\sigma^2\,\mathbb{E}\sum_i h_i^2(a_i\pm g_i)^2$ are analytic penalties on the sum and the difference of the two paths' sensitivities.}
\label{tab:r29arms}
\end{table}

\begin{table}[t]
\centering
\small
\begin{tabular}{>{\raggedright\arraybackslash}p{1.1cm}>{\raggedright\arraybackslash}p{4.4cm}>{\raggedright\arraybackslash}p{4.3cm}>{\raggedright\arraybackslash}p{1.9cm}>{\raggedright\arraybackslash}p{2.4cm}}
\toprule
Row & Question & Per-seed condition & Seeds & Verdict \\
\midrule
H29.1 & Sharing is more oppositional than independent draws & $L(S,I)\wedge L(S,J)$ & 10/10; 9 with fit & supported, fit comparable \\
H29.2a & The expected linear penalty suffices & $L(P,B)\wedge D_B<D_P/2$ & 10/10; 10 with fit & supported, fit comparable \\
H29.2b & The initial split matters & $L(S,E)\wedge D_E<D_S\wedge|T_E/T_S-1|\le0.2$ & 10/10; 10 with fit & supported, fit comparable \\
H29.2c & Extra difference pressure acts selectively (linear) & $L(S,G)\wedge L(U,G)\wedge\dots$ & 10/10; 6 with fit & supported, fit unresolved \\
H29.2d & Same in tanh & $L(S,G)\wedge L(U,G)\wedge\dots$ & 10/10; 10 with fit & supported, fit comparable \\
H29.3 & Linear shared noise usually gives a counterweight & $C_S>0\wedge S_{\mathrm{w}}<0$ & 7/10 & intermediate \\
H29.4 & Aggregate output protection & $K_S>0$ & 3/10 & not supported (exploratory) \\
\bottomrule
\end{tabular}
\caption{R29 verdicts, tested in the fixed order shown; testing stops at the first row that is not supported, and later rows are exploratory. $L(X,Y)$ means $C_X-C_Y>0.10$ and $C_Y<-0.10$ in the same seed. 9--10 seeds: supported; 6--8: intermediate; 0--5: not supported. A supported row is fit-comparable only if at least 9 seeds also have held-out fits within 0.01 for every compared pair.}
\label{tab:r29rows}
\end{table}

\paragraph{Results.}
\begin{itemize}[leftmargin=*]
\item Sharing is more oppositional than independent draws, at matched marginal noise and at matched sum coefficient (H29.1, 10/10, fit comparable).
\item Injected noise is not needed. The analytic sum penalty alone produces opposition ($C=+0.28$, 10/10 positive), and adding the difference penalty turns it into near-perfect cooperation ($C=-1.00$) at comparable fit (H29.2a, 10/10).
\item The initial split matters. Equalizing it at a fixed initial function makes shared-noise training cooperative: the median $C$ moves from $+0.11$ to $-0.30$, with no seed positive, and every seed satisfies the paired rule at comparable fit and total sensitivity (H29.2b, 10/10). Seven of the ten seeds change sign from opposition to cooperation; the other three were already slightly cooperative under shared noise.
\item The difference penalty acts selectively. Added to shared noise, it removes opposition, while an extra sum penalty keeps it. This holds with a linear branch (10/10, fit unresolved: 6/10 seeds within the fit tolerance for every pair) and with a tanh branch (10/10, fit comparable).
\item The sequence stops at H29.3. Linear shared noise gives a counterweight by both $C$ and the selector-weighted correlation in 7 of 10 seeds, an intermediate result. Its opposition is weak (median $C=+0.11$).
\item Protection is rare. $K>0$ in 3 of 10 linear and 4 of 10 tanh shared-noise networks; four linear and six tanh networks oppose ($C>0$) without protecting ($K\le0$) (exploratory after the stop).
\item Weight decay on both readouts, which shrinks the parts and not only the sum, removes opposition in every seed in both branch families (descriptive).
\end{itemize}

\paragraph{What this shows.} Within this system, sharing changes which splits are penalized, and the initial split, through the optimization path, selects which of the equally priced splits is reached. The sign of the coupling is therefore not fixed by the loss alone; in these runs it depends on both the penalty and the initialization. The opposition that results is mostly not protective: the downstream path pushes back along the direction of the damage but overshoots it or adds response energy in other directions ($K=2\eta-q\le0$; exploratory). The study covers one toy architecture. Equalizing the initial split also changes the factor geometry seen by the optimizer, so H29.2b establishes dependence on initialization without isolating a single implicit-bias mechanism; relative initialization scales are known to change the implicit bias of gradient methods \citep{azulay2021initialization}, and dropout has implicit as well as explicit regularization effects \citep{wei2020dropout}.

\section{Transformers: the counterweight is mostly the normalization}
\label{sec:tfm}
\paragraph{Setup.} We trained 3-layer pre-LN transformers ($d_{\text{model}}=64$, 4 heads of width 16, MLP width 128, learned positions) from scratch on an induction task: 16 random tokens from a vocabulary of 32, repeated once, with the loss on the repeated half. Arms: no dropout; whole-head dropout at rate $0.2$ (DropHead, \citealp{zhou2020drophead}); elementwise dropout at rate $0.1$ on attention and MLP residual writes; and no LayerNorm anywhere. Eight seeds per arm, 2000 Adam steps at learning rate $10^{-3}$; every run reached accuracy at least $0.99$ on the repeated half. The readout $y$ is the logit margin of the correct token over the mean logit. For each seed we ablate the four heads of layers 0--1 with the largest damage after downstream recomputation, the rule of Section~\ref{sec:mlp}, which favours relays; the Pythia rounds use frozen damage instead.

\paragraph{Without dropout, the per-example counterweight is concentrated in the LayerNorm.} The total readout is a counterweight in every seed (median $\rho=-0.20$; Table~\ref{tab:r14}). Splitting the response shows where it comes from. The LayerNorm term opposes the direct effect in all eight seeds (median $c^{\text{LN}}_{dr}=-0.77$). The block term has a positive unnormalized coupling (median $c^{\text{blocks}}_{dr}=+0.29$) but a median block correlation near zero: $\rho_{\text{blocks}}$ has median $-0.02$, and it stays within $\pm0.05$ of zero in every arm. The blocks shift the mean output in the direction of the mean direct effect. A zero correlation does not exclude a nonlinear dependence of $r_{\text{blocks}}$ on $d$; we measured only the linear part. Models trained without LayerNorm show no per-example counterweight ($\rho=-0.002$). In these models, the linear per-example opposition we measure is concentrated in the final normalization step.

\paragraph{Whole-head dropout moves the blocks.} DropHead lowers the block coupling toward zero (median $+0.04$ against $+0.29$; one-sided $p=0.003$; four of eight seeds negative) and deepens the total counterweight ($\rho=-0.36$ against $-0.20$; one-sided exact Mann--Whitney $p=7.8\times10^{-5}$, complete separation, exploratory) while the LayerNorm coupling strengthens (one-sided $p=0.001$, exploratory). These medians do not apportion the change in $\rho$ between the two terms. Elementwise residual dropout shows no detectable effect on the blocks ($p=0.93$; not an equivalence test). Each arm was compared with no dropout; the two dropout arms were not compared with each other, and they differ in rate and site as well as granularity. Our preregistered hypothesis required both forms of dropout to lower the block term, so it is not supported as stated. Read in the light of the shared-draw result of Section~\ref{sec:mlp}, DropHead perturbs a head's whole output with one draw that every later reader sees, as an ablation does; residual dropout perturbs coordinates of a sum. This reading was formed after the result. The block term separates by arm early in training (Figure~\ref{fig:tfm_traj}).

\paragraph{A shared mask moves the blocks more than split masks.} We then tested that reading with ten fresh seeds per arm and the protocol frozen in advance (Table~\ref{tab:r24}). Each reader of a head output (the MLP of the same layer, every later sublayer and the final readout) received the head through its own copy of the residual stream, so that masks could be shared or split without changing their law. With one mask for every reader, which is standard DropHead, the block coupling falls from $+0.25$ to $-0.03$ ($p=0.003$), replicating the earlier round. With one mask for the final readout and an independent one for all later sublayers it stays at $+0.21$ ($p=0.45$ against no dropout), and with one mask per reader at $+0.16$ ($p=0.19$); the shared mask is lower than both ($p=0.007$ and $p=1.2\times10^{-4}$). The non-significant split-arm contrasts with no dropout do not show that split masks have no effect. The LayerNorm term strengthens under all three ($c^{\text{LN}}_{dr}$ from $-0.76$ to between $-0.86$ and $-0.91$), so rescaling does not need a shared perturbation, but the blocks do. Under the shared mask $\rho_{\text{blocks}}$ also moves, slightly ($-0.08$ against $-0.01$, two-sided $p=0.001$, secondary).

\begin{table}[t]
\centering
\small
\begin{tabular}{lrrrrrr}
\toprule
Arm & $c^{\text{blocks}}_{dr}$ & $<0$ & $\rho_{\text{blocks}}$ & $c^{\text{LN}}_{dr}$ & $\rho$ & $p$ \\
\midrule
No dropout & +0.25 & 2/10 & -0.01 & -0.76 & -0.17 & -- \\
DropHead, one mask for every reader & -0.03 & 6/10 & -0.08 & -0.86 & -0.39 & -- \\
DropHead, direct readout split from later sublayers & +0.21 & 2/10 & -0.02 & -0.89 & -0.30 & 0.007 \\
DropHead, one mask per reader & +0.16 & 0/10 & +0.00 & -0.91 & -0.29 & $1.2\times10^{-4}$ \\
\bottomrule
\end{tabular}
\caption{Shared versus split DropHead in 3-layer transformers (10 fresh seeds per arm; protocol frozen before the run; medians over seeds). $p$: one-sided Mann--Whitney that one shared mask gives a lower $c^{\text{blocks}}_{dr}$ than the arm in the row. One shared mask against no dropout: $p=0.003$.}
\label{tab:r24}
\end{table}

\begin{table}[t]
\centering
\small
\begin{tabular}{lrrrrrr}
\toprule
Arm & $\rho$ & $c^{\mathrm{LN}}_{dr}$ & $c^{\mathrm{blocks}}_{dr}$ & $\rho_{\mathrm{blocks}}$ & blocks $<0$ & min acc. \\
\midrule
No dropout & -0.20 & -0.77 & +0.29 & -0.02 & 0/8 & 0.997 \\
DropHead 0.2 & -0.36 & -0.86 & +0.04 & -0.05 & 4/8 & 0.996 \\
Residual dropout 0.1 & -0.20 & -0.80 & +0.39 & -0.01 & 0/8 & 0.996 \\
No LayerNorm & -0.00 & 0.00 & +1.00 & -0.00 & 0/8 & 0.991 \\
\bottomrule
\end{tabular}
\caption{Transformers (8 seeds per arm). Entries are medians over seeds of the per-seed median over the top-4 heads.}
\label{tab:r14}
\end{table}

\begin{figure}[t]
\centering
\includegraphics[width=\linewidth]{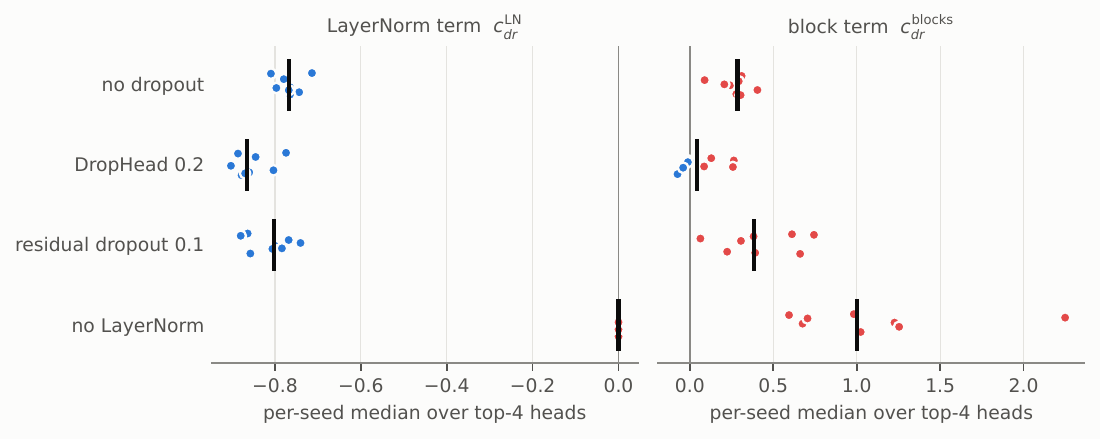}
\caption{Transformers: per-seed LayerNorm and block terms of the downstream response to head ablation. Eight seeds per arm.}
\label{fig:tfm}
\end{figure}

\begin{figure}[t]
\centering
\includegraphics[width=0.75\linewidth]{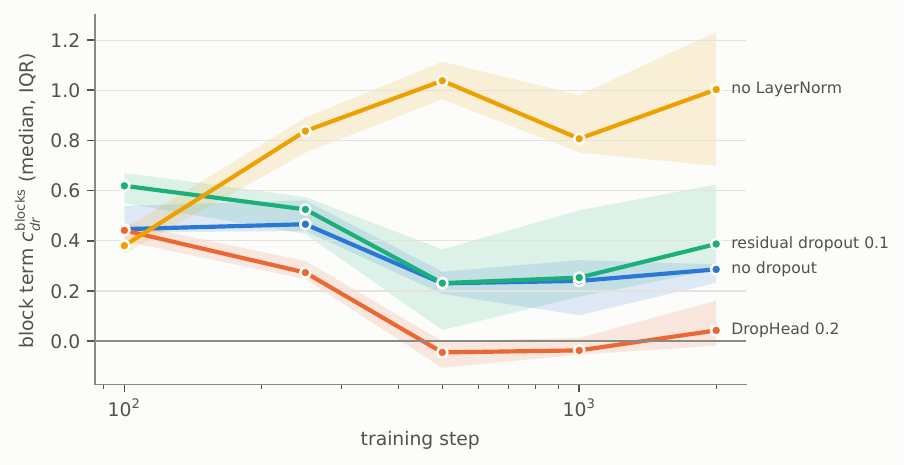}
\caption{Block coupling during training in transformers; median and interquartile band over eight seeds.}
\label{fig:tfm_traj}
\end{figure}

\paragraph{Why rescaling opposes.} With the final normalization $\mathrm{LN}(x)=\gamma\odot(x-\mu(x))/\sigma(x)+\beta$, the frozen and recomputed passes differ only in $\mu$ and $\sigma$. A head whose write is large and aligned with the residual stream raises $\sigma$; replacing it by its mean usually lowers $\sigma$, so the recomputed pass rescales every surviving direction upward by $\sigma_{\text{clean}}/\sigma_{\text{abl}}>1$. Because most of the margin is carried by components other than the ablated head, the surviving margin is positive and its rescaling raises $y$, opposing a direct effect that lowered it. Appendix~\ref{app:ln} gives the exact expression.

\section{Where do learned counterweights come from?}
\label{sec:sweep}
In 7--9B models renormalization accounts for at most 4.5\% of the recruitment of downstream directions \citep{ahmad2026dose}; in our 3-layer models trained without dropout the per-example opposition is concentrated in the final normalization. We asked whether two things the small models lack, depth and task diversity, produce block-level counterweights. The protocol crossed 3 and 6 layers with a single induction task and a three-task mixture (repeat, reverse, shift by one, selected by a task token), with five fresh seeds per cell, no dropout, and the readout and head-selection rule of Section~\ref{sec:tfm} (Table~\ref{tab:r16}).

The answer is no, and the direction is the opposite of what we were looking for. None of the three preregistered hypotheses holds: the block coupling is not lower with depth ($p=1.0$) or with diversity ($p=0.79$), and no cell has a negative median block coefficient $c^{\text{blocks}}_{dr}$ (the median $\rho_{\text{blocks}}$ is $-0.03$ in the 3-layer single-task cell and positive in the other three). Instead, depth makes the blocks a per-example relay. In 6-layer models $\rho_{\text{blocks}}$ is positive in every seed (single-task cells: median $+0.30$ against $-0.03$ at 3 layers; two-sided $p=0.008$, exploratory). Task diversity weakens the LayerNorm counterweight (3-layer cells: median $c^{\text{LN}}_{dr}=-0.47$ against $-0.74$, two-sided $p=0.008$, exploratory). Combining both, the total coupling of 6-layer three-task models is positive: the total readout is a relay ($\rho=+0.20$ median, positive in four of five seeds).

\begin{table}[t]
\centering
\small
\begin{tabular}{lrrrrrr}
\toprule
Cell & $\rho$ & $c^{\mathrm{LN}}_{dr}$ & $c^{\mathrm{blocks}}_{dr}$ & $\rho_{\mathrm{blocks}}$ & $\rho_{\mathrm{blocks}}>0$ & min acc. \\
\midrule
3 layers, one task & -0.20 & -0.74 & +0.06 & -0.03 & 0/5 & 0.999 \\
6 layers, one task & -0.22 & -0.69 & +0.37 & +0.30 & 5/5 & 0.998 \\
3 layers, three tasks & -0.04 & -0.47 & +0.25 & +0.02 & 4/5 & 0.976 \\
6 layers, three tasks & +0.20 & -0.60 & +2.45 & +0.29 & 5/5 & 0.998 \\
\bottomrule
\end{tabular}
\caption{Depth and task diversity without dropout (five seeds per cell). Medians over seeds of the per-seed median over the top-4 heads.}
\label{tab:r16}
\end{table}

In the cells we trained, adding depth and task diversity moved networks away from block counterweights. Whatever produces the learned counterweights of large models either appears at a scale we did not reach or comes from something these synthetic tasks do not contain, such as the statistics of natural language. Measuring the LayerNorm and block terms across public checkpoint series of increasing size is the direct way to find where the transition happens.

\section{Pythia: learned block counterweights at scale}
\label{sec:pythia}
The small models of Sections~\ref{sec:tfm} and~\ref{sec:sweep} never produced block-level counterweights without dropout. We therefore measured the same decomposition on public checkpoints that were trained without dropout and at far larger scale: Pythia \citep{biderman2023pythia} and the PolyPythias \citep{vanderwal2025polypythias}, which add nine further training seeds of the 14M--410M models. Every configuration we loaded has attention and hidden dropout set to 0, a parallel residual stream and an untied unembedding. Each of three rounds was frozen in a dated protocol before its own measurements, and the later two reuse checkpoints measured in the first and must reproduce them: a sweep over size and training time, a dose test that asks what kind of response the counterweight is, and a specificity test that asks whether it responds to the ablated head or to any perturbation of the same size.

\paragraph{Setup.} Two tasks. In \emph{induction} a sequence of 24 tokens drawn from a pool of word tokens is repeated once, and $y$ is the logit of the correct token minus the mean logit at every position whose next token is inducible. The word-token pool was introduced by an amendment, frozen before any hypothesis was evaluated, after tokens with degenerate unembeddings were found to dominate the readout in some runs. In \emph{IOI}, 12 templates in the style of \citet{wang2023ioi}, $y$ is the logit of the indirect object minus that of the subject. For each run and task we take the 8 heads of layers $0,\dots,L-2$ with the largest direct-effect damage $E[d^2]$ on a selection split; this criterion does not depend on $r$, unlike the total damage used in Section~\ref{sec:tfm}, which favours relays. Heads with damage below $10^{-3}$ are dropped, and a run with fewer than four remaining heads is out of domain. The run-level statistic is the median over its heads, and the run is the unit of analysis. Runs enter confirmatory tests only if they pass a bookkeeping gate on the split $r=r_{\text{LN}}+r_{\text{blocks}}$, a competence gate (top-1 accuracy at least $0.5$ for induction, $y>0$ on at least 75\% of IOI prompts) and a tail gate (the top 1\% of samples carry at most half of the variance of $y$). All runs used fp32 and eager attention on one consumer GPU.

\subsection{Block counterweights with size and over training}
At the final checkpoint (Table~\ref{tab:r17size}) the per-example block term is a counterweight at 410M in both tasks. For IOI, the preregistered primary cell, the median $\rho_{\text{blocks}}$ over 9 gated runs is $-0.45$ (8 of 9 negative; one-sided Wilcoxon $p=0.020$); seed 4 fails the competence gate. For induction it is $-0.73$ over 10 runs ($p=0.002$). At 160M the block term is a counterweight on induction ($-0.33$, 6 gated runs, $p=0.016$) and not on IOI ($+0.06$, 10 runs). Below 160M too few runs pass the gates for a test. The single runs of 1B and 1.4B are stronger counterweights in both tasks ($\rho_{\text{blocks}}$ between $-0.74$ and $-0.92$). Across gated runs $\rho_{\text{blocks}}$ falls with log parameter count (Spearman $-0.76$ for induction, $n=23$, Holm $p=2\times10^{-4}$; $-0.62$ for IOI, $n=19$, Holm $p=0.004$, where the gated runs span only 160M and 410M). These correlations use gated runs through 410M, five sizes for induction and two for IOI; the gates condition on competence, so the included population changes with size. The share of the per-example counterweight carried by LayerNorm, $\sum E[d\,r_{\text{LN}}]/\sum E[d\,r]$ over a run's selected heads (defined when $\sum E[d\,r]<0$), does not fall with size as we had predicted; with a logit-difference readout it is close to zero at every size. With a different estimator, the final-LayerNorm share of mean compensation falls from 0.15 at 160M to 0.03 at 410M \citep{withinnoise2026trophic}, so this statement holds only for our per-example definition. Unlike the 3-layer models of Section~\ref{sec:tfm}, where the blocks only shifted the mean, the blocks of these models respond to each example in proportion to the direct effect, and against it.

Within training (Table~\ref{tab:r17time}; original run and seeds 1 and 2), the block term starts as a relay and turns into a counterweight. At 410M the earliest gated IOI checkpoint, step 4000, has $\rho_{\text{blocks}}$ between $+0.59$ and $+0.79$ in the three runs, and the final checkpoint between $-0.59$ and $-0.76$. Over both sizes and tasks $\rho_{\text{blocks}}$ at the final checkpoint is below its value at the earliest gated checkpoint in all 11 evaluable trajectories, but the earliest value is positive in only 5 of 6 IOI and 4 of 5 induction trajectories, so the preregistered relay-first prediction holds for IOI and fails for induction. The ordering repeats the dynamics of the two-path networks (Figure~\ref{fig:traj}) and the trajectory of mean compensation in Pythia-410M reported by \citet{withinnoise2026trophic}.

\begin{table}[t]
\centering\small
\caption{Pythia final checkpoints (step 143000). Medians over gated runs of the run-level medians over selected heads. $n$: gated runs of 10 (1 for 1B and 1.4B). comp: joint top-3 mean compensation of the original run.}
\label{tab:r17size}
\begin{tabular}{llrrrrrrr}
\toprule
Size & Task & $n$ & $\rho$ & $\rho_{\text{LN}}$ & $\rho_{\text{blocks}}$ & $c^{\text{blocks}}_{dr}$ & LN share & comp \\
\midrule
14m & induction_w & 1 & -0.20 & -0.33 & -0.18 & -0.59 & -- & -1.24 \\
31m & induction_w & 2 & -0.12 & -0.33 & -0.02 & +0.07 & -- & -- \\
70m & induction_w & 4 & -0.19 & -0.31 & -0.18 & -0.21 & +0.29 & -- \\
160m & induction_w & 6 & -0.41 & -0.43 & -0.33 & -0.20 & +0.58 & -0.59 \\
410m & induction_w & 10 & -0.80 & -0.63 & -0.73 & -0.33 & +0.20 & +0.35 \\
1b & induction_w & 1 & -0.78 & -0.60 & -0.74 & -0.59 & +0.25 & +0.56 \\
1.4b & induction_w & 1 & -0.88 & -0.60 & -0.88 & -0.47 & +0.13 & -0.50 \\
\midrule
14m & ioi & 0 & -- & -- & -- & -- & -- & -- \\
31m & ioi & 0 & -- & -- & -- & -- & -- & -- \\
70m & ioi & 0 & -- & -- & -- & -- & -- & -- \\
160m & ioi & 10 & +0.06 & -0.13 & +0.06 & +0.00 & +0.01 & +0.33 \\
410m & ioi & 9 & -0.45 & -0.10 & -0.45 & -0.15 & +0.02 & +0.68 \\
1b & ioi & 1 & -0.82 & -0.34 & -0.82 & -0.50 & +0.01 & +0.15 \\
1.4b & ioi & 1 & -0.92 & -0.05 & -0.92 & -0.38 & +0.00 & +0.50 \\
\bottomrule
\end{tabular}
\end{table}

\begin{table}[t]
\centering\small
\caption{Training trajectories (original run, seeds 1 and 2). Medians over gated runs; $n$ gated runs of 3.}
\label{tab:r17time}
\begin{tabular}{llrrrrr}
\toprule
Size & Task & Step & $n$ & $\rho_{\text{blocks}}$ & $c^{\text{blocks}}_{dr}$ & comp \\
\midrule
160m & induction_w & 0 & 0 & -- & -- & -- \\
160m & induction_w & 512 & 0 & -- & -- & -- \\
160m & induction_w & 1000 & 0 & -- & -- & -- \\
160m & induction_w & 2000 & 3 & +0.06 & +0.05 & -1.14 \\
160m & induction_w & 4000 & 3 & -0.24 & -0.02 & -0.97 \\
160m & induction_w & 8000 & 3 & -0.34 & -0.13 & -0.39 \\
160m & induction_w & 16000 & 3 & -0.50 & -0.16 & -0.24 \\
160m & induction_w & 32000 & 3 & -0.55 & -0.17 & +0.22 \\
160m & induction_w & 64000 & 3 & -0.74 & -0.37 & +0.51 \\
160m & induction_w & 143000 & 2 & -0.42 & -0.20 & -0.38 \\
160m & ioi & 0 & 0 & -- & -- & -- \\
160m & ioi & 512 & 0 & -- & -- & -- \\
160m & ioi & 1000 & 0 & -- & -- & -- \\
160m & ioi & 2000 & 0 & -- & -- & -- \\
160m & ioi & 4000 & 0 & -- & -- & -- \\
160m & ioi & 8000 & 3 & +0.28 & +0.05 & -0.10 \\
160m & ioi & 16000 & 3 & +0.24 & +0.02 & +0.31 \\
160m & ioi & 32000 & 3 & -0.08 & -0.17 & +0.31 \\
160m & ioi & 64000 & 3 & -0.42 & -0.16 & +0.26 \\
160m & ioi & 143000 & 3 & +0.18 & +0.01 & -0.01 \\
\midrule
410m & induction_w & 0 & 0 & -- & -- & -- \\
410m & induction_w & 512 & 0 & -- & -- & -- \\
410m & induction_w & 1000 & 0 & -- & -- & -- \\
410m & induction_w & 2000 & 3 & +0.22 & +0.27 & -1.63 \\
410m & induction_w & 4000 & 3 & -0.25 & -0.09 & -0.53 \\
410m & induction_w & 8000 & 3 & -0.38 & -0.09 & +0.10 \\
410m & induction_w & 16000 & 3 & -0.59 & -0.19 & +0.40 \\
410m & induction_w & 32000 & 3 & -0.70 & -0.26 & +0.35 \\
410m & induction_w & 64000 & 3 & -0.82 & -0.39 & +0.33 \\
410m & induction_w & 143000 & 3 & -0.84 & -0.38 & +0.35 \\
410m & ioi & 0 & 0 & -- & -- & -- \\
410m & ioi & 512 & 0 & -- & -- & -- \\
410m & ioi & 1000 & 0 & -- & -- & -- \\
410m & ioi & 2000 & 0 & -- & -- & -- \\
410m & ioi & 4000 & 3 & +0.70 & +0.13 & -0.65 \\
410m & ioi & 8000 & 3 & +0.20 & +0.02 & -0.17 \\
410m & ioi & 16000 & 3 & -0.08 & -0.01 & +0.27 \\
410m & ioi & 32000 & 3 & -0.58 & -0.08 & +0.48 \\
410m & ioi & 64000 & 3 & -0.69 & -0.18 & +0.54 \\
410m & ioi & 143000 & 3 & -0.73 & -0.21 & +0.59 \\
\bottomrule
\end{tabular}
\end{table}

\subsection{Opposition at small doses}
A negative $\rho_{\text{blocks}}$ can come from two different things: a coupling in the network's Jacobian at the clean point that maps the head's perturbation onto an opposing direction, or curvature of the downstream computation, such as saturation, which only shows under a large perturbation. Correlation cannot separate the two. If $r_{\text{blocks}}(\alpha)=\alpha^k g$ for a perturbation scaled by $\alpha$, then $\mathrm{corr}(\alpha d,\alpha^k g)$ does not depend on $\alpha$, whatever the order $k$; we checked this numerically on a synthetic quadratic response, for which $\rho$ is identical at every dose to $10^{-9}$.

We therefore ablated each head by a dose, $z_h\to z_h+\alpha(\bar z_h-z_h)$ with $\alpha\in\{0,0.03,0.1,0.3,1\}$, where $\alpha=1$ is the mean ablation used so far. The frozen pass is linear in the residual stream, so $d(\alpha)=\alpha\,d(1)$ exactly. Writing $r_{\text{blocks}}(\alpha)=\alpha j+\alpha^2q+O(\alpha^3)$, the centred slope $b(\alpha)=\mathrm{cov}(d,r_{\text{blocks}})/\mathrm{var}(d)$ equals $b_1+\alpha b_2+\dots$, so $b(0.03)$ approximates the first-order coupling up to a correction of order $0.03$, and $\Lambda=b(0.03)/b(1)$ is close to 1 for a first-order response and close to $0.03$ for a purely second-order one. The protocol fixed the decision rules before any checkpoint was measured; its labels describe finite-dose criteria. The block counterweight is called first order if the median $\rho_{\text{blocks}}(0.03)\le-0.1$ and $b_{\text{blocks}}(0.03)$ is negative by a one-sided Wilcoxon test after Holm correction over the two primary cells (410M, both tasks); and the response is called linear if the median $\Lambda$ over runs with $b_{\text{blocks}}(1)<0$ lies in $[0.5,2]$, higher-order dominated if it is below $0.5$. A purely quadratic response predicts the latter ($\Lambda=0.03$). Every invocation first had to pass the synthetic order check ($\Lambda=1.000$ for a linear and $0.0300$ for a quadratic response), every run had to reproduce exact linearity of $d$ and a zero-dose null, and every final checkpoint already measured in the size sweep had to reproduce its selected heads and its $\rho_{\text{blocks}}(1)$ within $10^{-3}$. All 74 records reproduced it (largest difference $2.7\times10^{-4}$).

Both primary cells meet the preregistered finite-dose criteria (Table~\ref{tab:r18}). In induction at 410M, $b_{\text{blocks}}(0.03)$ is negative in all 10 gated runs (Holm $p=0.002$), the median $\rho_{\text{blocks}}(0.03)$ is $-0.81$, and the median $\Lambda$ is $1.25$ with a bootstrap 95\% interval of $[1.16,1.80]$ over 9 runs. In IOI, $b_{\text{blocks}}(0.03)$ is negative in 8 of 9 gated runs (Holm $p=0.006$), the median $\rho_{\text{blocks}}(0.03)$ is $-0.55$, and the median $\Lambda$ is $0.92$ $[0.61,1.12]$ over 8 runs. Both cells meet the preregistered linearity rule. The opposition is already present for a perturbation of 3\% of the ablation. No finite set of doses identifies the derivative at zero: a response can vanish to first order and still take any slopes at the measured doses. Across all ten 410M runs, including the IOI run excluded from the confirmatory tests, the median of the per-run block slopes is $-0.46$, $-0.46$, $-0.43$ and $-0.32$ for induction at $\alpha=0.03$, $0.1$, $0.3$ and $1$, and $-0.12$, $-0.12$, $-0.12$ and $-0.11$ for IOI (a post hoc description of the measured doses). These measurements disfavor a purely quadratic response over the measured range; they leave the derivative at zero unidentified. In induction the interval excludes 1: $\Lambda$ exceeds 1 in all nine runs, so over the measured doses the slope weakens toward full ablation rather than growing. At 160M, IOI shows no first-order counterweight (4 of 10 runs negative), as predicted; induction keeps only 5 gated runs, below the six required for a test (descriptive median $\Lambda=1.49$). The single runs of 1B and 1.4B have $\Lambda$ between $0.93$ and $1.31$.

\begin{table}[t]
\centering\small
\caption{Dose test at step 143000. Medians over gated runs of run-level medians over selected heads. $b$: centred regression slope of $r_{\text{blocks}}$ on $d$; $\Lambda=b(0.03)/b(1)$ per run (runs with $b(1)<0$).}
\label{tab:r18}
\begin{tabular}{llrrrrrr}
\toprule
Size & Task & $n$ & $\rho_{\text{blocks}}(0.03)$ & $\rho_{\text{blocks}}(1)$ & $b(0.03)$ & $b(1)$ & median $\Lambda$ \\
\midrule
160m & induction_w & 5 & -0.48 & -0.35 & -0.58 & -0.33 & +1.49 \\
410m & induction_w & 10 & -0.81 & -0.73 & -0.46 & -0.32 & +1.25 \\
1b & induction_w & 1 & -0.75 & -0.74 & -0.74 & -0.60 & +1.23 \\
1.4b & induction_w & 1 & -0.91 & -0.88 & -0.60 & -0.46 & +1.31 \\
\midrule
160m & ioi & 10 & +0.04 & +0.06 & +0.01 & +0.00 & +1.00 \\
410m & ioi & 9 & -0.55 & -0.45 & -0.13 & -0.12 & +0.92 \\
1b & ioi & 1 & -0.73 & -0.82 & -0.54 & -0.57 & +0.94 \\
1.4b & ioi & 1 & -0.92 & -0.92 & -0.34 & -0.37 & +0.93 \\
\bottomrule
\end{tabular}
\end{table}

In the exploratory trajectories of 410M (three runs), the early relay is already present at dose $0.03$: at step 4000 $b_{\text{blocks}}(0.03)$ is positive in all three IOI runs ($+0.07$ to $+0.15$). For induction $\Lambda$ lies between $1.79$ and $2.49$ at step 4000 and between $1.13$ and $1.41$ from step 16000 on.

\paragraph{What this does and does not show.} That downstream responses are linear in the dose of an intervention has been shown per downstream direction in 7--9B models \citep{ahmad2026dose}. What the dose test adds is that the cross-example opposition we measure in Pythia is already present at 3\% of the ablation, at the scale and in the runs where it appears. Two limits remain. $\Lambda$ is a finite difference at $\alpha=0.03$, not an exact derivative. More importantly, a first-order negative coupling could still be a generic contraction that would shrink any perturbation of the residual stream, rather than a response specific to what the ablated head computes; apparent self-repair in mixture-of-experts models has been found to be no larger than the shrinkage of random noise of the same size \citep{hajahmed2026moe}. The next subsection tests this directly. Our evidence also stops at 1.4B parameters, and it covers a single model family; in Pythia models from 2.8B to 12B, mean repair after the ablation of retrieval heads has been reported to decline \citep{gupta2026brittle}.

\subsection{Part of the counterweight is specific to the ablated head}
A third protocol, frozen before any checkpoint was measured, compares the head's own perturbation with random perturbations of the same size, injected at the same place. For every selected head and example, the head's perturbation is $e=\bar z_h-z_h$, the full mean ablation. Each control replaces $e$ by a perturbation of the same head's output before its output projection: either $Qe$ with $Q$ a random orthogonal matrix in the head's space, or a Gaussian draw. It is then rescaled in one of two ways. In the norm-matched controls, the write $u\,W_{O,h}^{\top}$ has the same norm as the head's on every example and position. In the damage-matched controls, one scalar per head equalizes the readout damage $E[d^2]$. There are three draws per control, and each goes through the same passes as the head; $S$ uses the mean over draws of the control's $\rho_{\text{blocks}}$. The statistic is $S=\rho_{\text{blocks}}(\text{head})-\rho_{\text{blocks}}(\text{control})$, taken as the median over in-domain heads and then over gated runs. The protocol called a cell \emph{specific} if $S<0$ by a one-sided Wilcoxon test (Holm over the two primary cells, with the norm-matched rotation as primary control) and the median $S\le-0.2$. It called a cell \emph{generic} if $S$ was not significant, its interval lay inside $[-0.1,0.1]$, and the control itself was opposed ($\rho_{\text{blocks}}(\text{control})\le-0.1$). We predicted \emph{specific} in both cells. Every final checkpoint already measured in the dose test reproduced its selected heads and $\rho_{\text{blocks}}(1)$ exactly (56 records, largest difference $0$).

In induction at 410M the counterweight is specific by the preregistered rule (Table~\ref{tab:r18c}). The head's perturbation is opposed with a median $\rho_{\text{blocks}}$ of $-0.73$, the norm-matched rotation with $-0.39$, and $S=-0.33$ (95\% interval $[-0.37,-0.30]$, Holm $p=0.004$, 10 runs). All four controls agree, with $S$ between $-0.33$ and $-0.44$. Random perturbations of the same write norm are opposed too, so part of the opposition is generic. A difference of correlations is not an additive share of the response, so we do not state what fraction of it is specific. The norm-matched controls produce only about 4\% of the head's readout damage (median ratio $0.04$), because a random direction in the head's output space barely reaches the readout; the damage-matched controls remove that difference and give the most negative $S$. In IOI at 410M the cell is inconclusive: $S=-0.13$ $[-0.30,+0.01]$, Holm $p=0.082$, and the Gaussian controls give $S\approx0$. It meets neither the specific nor the generic criterion, since its interval is not inside $[-0.1,0.1]$. Our prediction held for induction and was not shown for IOI. We did not test whether the two tasks differ from each other. At 160M, IOI runs the other way: in all four controls the head's perturbation is opposed less than random ones ($S$ between $+0.10$ and $+0.27$). The single runs of 1B and 1.4B have negative $S$ in both tasks (between $-0.34$ and $-0.56$; descriptive, since a single run cannot meet the criterion).

\begin{table}[!htbp]
\centering\small
\caption{Specificity test at step 143000. $S=\rho_{\text{blocks}}(\text{head})-\rho_{\text{blocks}}(\text{control})$ per head, median over in-domain heads per run, then median over gated runs; interval: bootstrap 95\% CI of the median. Controls are added to the head's own output: a random rotation or Gaussian draw, rescaled to the head's write norm (norm) or to its readout damage (damage), three draws each. $p$: one-sided Wilcoxon over runs, Holm over the two primary cells (first two rows), unadjusted elsewhere.}
\label{tab:r18c}
\resizebox{\linewidth}{!}{%
\begin{tabular}{lllrrrrcrl}
\toprule
Size & Task & Control & $n$ & $\rho$ head & $\rho$ control & $S$ & 95\% CI & $p$ & verdict \\
\midrule
410M & induction & rotation, norm & 10 & -0.73 & -0.39 & -0.33 & [-0.37, -0.30] & 0.004 & specific \\
410M & IOI & rotation, norm & 9 & -0.45 & -0.29 & -0.13 & [-0.30, +0.01] & 0.082 & inconclusive \\
\midrule
410M & induction & Gaussian, norm & 10 & -0.73 & -0.40 & -0.33 & [-0.36, -0.31] & 0.002 & specific \\
410M & induction & rotation, damage & 10 & -0.73 & -0.29 & -0.43 & [-0.46, -0.37] & 0.002 & specific \\
410M & induction & Gaussian, damage & 10 & -0.73 & -0.32 & -0.44 & [-0.49, -0.36] & 0.002 & specific \\
410M & IOI & Gaussian, norm & 9 & -0.45 & -0.45 & +0.01 & [-0.19, +0.07] & 0.367 & inconclusive \\
410M & IOI & rotation, damage & 9 & -0.45 & -0.36 & -0.07 & [-0.29, +0.04] & 0.180 & inconclusive \\
410M & IOI & Gaussian, damage & 9 & -0.45 & -0.44 & -0.00 & [-0.24, +0.10] & 0.367 & inconclusive \\
\midrule
160M & induction & rotation, norm & 5 & -0.35 & -0.25 & -0.12 & [-0.22, -0.03] & -- & insufficient \\
160M & induction & Gaussian, norm & 5 & -0.35 & -0.28 & -0.13 & [-0.20, -0.01] & -- & insufficient \\
160M & induction & rotation, damage & 5 & -0.35 & -0.25 & -0.13 & [-0.24, -0.03] & -- & insufficient \\
160M & induction & Gaussian, damage & 5 & -0.35 & -0.27 & -0.15 & [-0.24, -0.03] & -- & insufficient \\
160M & IOI & rotation, norm & 10 & +0.06 & -0.09 & +0.10 & [+0.05, +0.17] & 0.995 & inconclusive \\
160M & IOI & Gaussian, norm & 10 & +0.06 & -0.25 & +0.21 & [+0.13, +0.30] & 1.000 & inconclusive \\
160M & IOI & rotation, damage & 10 & +0.06 & -0.16 & +0.18 & [+0.09, +0.27] & 1.000 & inconclusive \\
160M & IOI & Gaussian, damage & 10 & +0.06 & -0.28 & +0.27 & [+0.16, +0.38] & 1.000 & inconclusive \\
\midrule
1B & induction & rotation, norm & 1 & -0.74 & -0.20 & -0.56 & -- & -- & single run \\
1B & IOI & rotation, norm & 1 & -0.82 & -0.33 & -0.37 & -- & -- & single run \\
1.4B & induction & rotation, norm & 1 & -0.88 & -0.39 & -0.42 & -- & -- & single run \\
1.4B & IOI & rotation, norm & 1 & -0.92 & -0.56 & -0.34 & -- & -- & single run \\
\bottomrule
\end{tabular}}
\end{table}

Over training (Table~\ref{tab:r18ctime}, three runs, exploratory) the specific part behaves differently in the two tasks. In IOI $S$ is positive at step 4000 in all three runs ($+0.44$ to $+0.47$) and negative at the final checkpoint ($-0.25$ to $-0.34$). Over the same interval the head's own coupling turns from relay to counterweight, and the control's moves in the same direction, less strongly (both are shown in the table). A change in the sign of $S$ is a change in ordering between the head and its controls, so it can come from either arm. In induction $S$ is negative at step 4000 in all three runs and more negative at the final checkpoint. An account in which a single suppressing head forms late in training \citep{dahiya2026copying} would fit the late change of sign of $S$ in IOI; we did not test it.

\begin{table}[!htbp]
\centering\small
\caption{Specificity over training in Pythia-410M (exploratory; three runs). Entries: $S$ against the norm-matched rotation; in parentheses $\rho_{\text{blocks}}$ of the head's own perturbation and of the control.}
\label{tab:r18ctime}
\begin{tabular}{llrrr}
\toprule
Task & Run & step 4000 & step 16000 & step 143000 \\
\midrule
IOI & original & +0.44 (+0.79 / +0.22) & +0.21 (+0.08 / -0.00) & -0.30 (-0.76 / -0.49) \\
IOI & seed 1 & +0.47 (+0.70 / +0.21) & +0.07 (-0.08 / -0.13) & -0.25 (-0.59 / -0.32) \\
IOI & seed 2 & +0.46 (+0.59 / +0.15) & -0.22 (-0.54 / -0.29) & -0.34 (-0.73 / -0.39) \\
\midrule
induction & original & -0.21 (-0.29 / -0.11) & -0.26 (-0.42 / -0.16) & -0.33 (-0.84 / -0.48) \\
induction & seed 1 & -0.11 (-0.21 / -0.11) & -0.36 (-0.59 / -0.24) & -0.33 (-0.84 / -0.45) \\
induction & seed 2 & -0.07 (-0.25 / -0.13) & -0.43 (-0.63 / -0.22) & -0.39 (-0.87 / -0.47) \\
\bottomrule
\end{tabular}
\end{table}

\paragraph{Related controls.} Random perturbations matched to the size of a natural one have been used to separate generic shrinkage from repair in mixture-of-experts models \citep{hajahmed2026moe}, and norm-matched random directions serve as the baseline for removing cross-layer components in Pythia checkpoints \citep{kim2026functional}; single-block bypass responses have been followed across Pythia pretraining \citep{tao2026bypass}. In the sources we searched we did not find a comparison of a single head's own perturbation with rotated or redrawn perturbations of the same head, scored by the per-example block coupling.

\paragraph{Limits of the control.} The controls perturb the head's output at the same site and with the same write norm or readout damage, but they do not pass through the head's own computation, and specificity is defined relative to this family of random directions. A downstream response that tracks a readout direction shared by the head and the controls is counted as generic. The evidence for specificity in IOI and at 1B and above is weak: the IOI cells are inconclusive, and the larger models are single runs.

\subsection{Training-like perturbations of a head (unregistered pilot)}
\label{sec:r30}
If counterweights in Pythia came from the training-time sharing of Section~\ref{sec:r29}, later blocks might oppose perturbations that resemble training updates of a head more than random perturbations of the same direct effect. We drafted a screen for this and ran our own pilot on Pythia-70M (checkpoints 0, 1000, 10000 and 143000; one head per layer 0--4, fixed at step 1000; 128 documents). Training-like perturbations were centred minibatch gradients of the head's output matrix, pushed through the head's activation, at the last position. Each was compared with a rotation that keeps its component along the readout and its norm.

The pilot argues against the idea, but it is exploratory, it was never registered, and its path and precision gates failed at the final checkpoint (step 143000). At step 10000 the training-like perturbations were opposed \emph{less} than their matched rotations (pooled $C$ $0.38$ against $0.46$; difference $-0.08$, 95\% document-bootstrap interval $[-0.12,-0.04]$; 0 of 5 heads positive). They were also not protected ($K=-0.93$). Mean ablation was opposed more than its own rotations and was protected ($K=+0.43$), but 77\% of its direct energy came from one head, and without that head the pooled $K$ is $-0.05$. Over all 40 heads of layers 0--4 at step 10000, $K$ under mean ablation is $+0.05$, with 13 of 40 heads positive. The generic opposition to random perturbations is what an adjacent-layer correction \citep{patrawala2026correct} would produce, and robustness of residual activations that depends on the direction of a perturbation has been reported before \citep{ferreira2026feature}. We stopped this line before any confirmatory run and report it so that the negative direction is on record.

\FloatBarrier
\section{A denoising account}
\label{sec:denoise}
Training with noise on a layer rewards any downstream computation that recovers the uncorrupted layer from the corrupted one, the objective that denoising autoencoders optimize explicitly \citep{vincent2008denoising}. If the units of the layer carry overlapping information, the downstream path can learn to pull each unit toward the value the others imply. A mean-ablation of one unit looks to such a path like a large noise event on that unit, and the path pushes back. The account makes a prediction that the bare sign rule does not: under noise, opposition to the ablation of unit $i$ should be stronger the more predictable $h_i$ is from $h_{-i}$.

We tested this in the two-path setting with the protocol frozen in advance. For all 16 units of $h_1$ we computed the held-out ridge $R^2$ of $h_i$ from the other units and the coupling $c_{dr,i}$, and correlated the two across units within each seed. The rank correlation is negative in 9 of 10 seeds under dropout and 8 of 10 under multiplicative noise, against 6 of 10 without noise (Table~\ref{tab:r15}), which meets the preregistered decision rule. As sign tests within arm these counts give unadjusted two-sided $p=0.02$, $0.11$ and $0.75$; the difference between arms was not tested. The effect is modest, with median rank correlations of $-0.21$ under dropout and $-0.24$ under multiplicative noise ($-0.07$ without noise) and one dropout seed at $+0.48$. We treat it as preliminary support and not as a test of the mechanism. Redundancy is necessary but not sufficient for compensation after neuron loss \citep{barrett2016optimal}, and attention heads are often linearly predictable from a few other heads \citep{shaikh2026linear}; a direct test would intervene on the predicted peers.

\begin{table}[h]
\centering
\small
\begin{tabular}{lrrr}
\toprule
Arm & seeds with $\mathrm{Spearman}<0$ & median Spearman & range \\
\midrule
No noise & 6/10 & -0.07 & [-0.20, +0.50] \\
Dropout 0.2 & 9/10 & -0.21 & [-0.52, +0.48] \\
Multiplicative & 8/10 & -0.24 & [-0.60, +0.41] \\
\bottomrule
\end{tabular}
\caption{Denoising prediction: per-seed rank correlation between $R^2(h_i\mid h_{-i})$ and $c_{dr,i}$ over all 16 units.}
\label{tab:r15}
\end{table}

\paragraph{A direct test failed.} We then tested the account where the training cause is known, in networks trained with unit-specific shared noise (Section~\ref{sec:mlp}), with the protocol frozen in advance. A denoising path should oppose perturbations that leave the manifold of clean hidden states more than perturbations along it. It does not. The downstream path cancels the direct path about equally on and off the manifold (median compensation $\gamma_N=0.97$ normal to it and $\gamma_T=1.02$ along it; 5 of 10 networks with a positive contrast). A peer-reference fingerprint reached its threshold in only 5 of 10 networks, and its validity check across all 40 networks of the four arms gave a Spearman correlation of $0.30$ with the manifold contrast (two-sided $p=0.062$). The three diagnostic predictions H28.1--H28.3 failed; H28.4, which we did not expect to hold reliably, gave 5 of 10 (Table~\ref{tab:ledger}). Our premise was probably wrong: independent multiplicative noise moves the hidden state along the manifold as well as off it, so a denoising path has no reason to act off the manifold only. These results do not distinguish broad cancellation from denoising that also acts along the manifold.

\section{Failed predictions}
\label{sec:negative}
Table~\ref{tab:ledger} lists all 42 registered predictions: 16 are marked failed, H17.4 and H18c.1 are mixed, H29.3 is intermediate and H29.4 is exploratory. We discuss here the failed and mixed outcomes that changed what we believed; U1--U3 are discussed in Section~\ref{sec:sweep}.
\begin{enumerate}[leftmargin=*]
\item \emph{Second-order account of dropout.} Expanding the dropout loss to second order around the clean network penalizes the total sensitivity $(a_i+b_i)^2$ of the output to unit $i$, where $a_i$ is the direct and $b_i$ the downstream sensitivity. The penalty favours $a_ib_i<0$ and its unconstrained optimum $b_i=-a_i$ is a perfect counterweight. Before training anything we checked the expansion on a fixed network: at dropout rate $0.05$ it underestimates the excess loss by 44\%, against a preregistered tolerance of 15\%. It also predicted that the median $\kappa$ would fall monotonically with the dropout rate. It does not: over rates $\{0,0.05,0.1,0.2,0.3,0.4\}$ the sequence is non-monotone (rank correlation between rate and median $\kappa$: $-0.49$), with counterweights in all three seeds at rate $0.2$ on $h_1$, and decoupling rather than opposition when dropout at rate $0.3$ was applied to both hidden layers.
\item \emph{Label noise.} Dropout and label noise share the slow-drift property of \citet{shalova2026singular}, so we bet that label noise would also produce counterweights. It produced no detectable shift at either level (two-sided $p=0.68$ and $0.73$, Table~\ref{tab:r12}).
\item \emph{Downstream noise as a null.} We predicted that dropout on $h_2$ would leave the coupling unchanged. It made it a near-perfect relay.
\item \emph{Endogenous absence.} We predicted that sparse ReLU activity would act as a natural dropout. It had no effect.
\item \emph{Both forms of dropout in transformers.} Residual dropout did not move the block term.
\item \emph{A relay without LayerNorm.} We predicted that transformers without LayerNorm would show $\rho>0$. They show $\rho\approx0$: the blocks shift the mean and do not co-vary with the direct effect.
\item \emph{Relay first in induction.} We predicted that in Pythia the block term would start as a relay. It does for IOI (5 of 6 trajectories), but on induction one of five trajectories is already slightly negative at its earliest gated checkpoint ($-0.08$), which fails the preregistered rule.
\item \emph{A shrinking LayerNorm share.} We predicted that the share of the counterweight carried by LayerNorm would fall with model size. It did not (Spearman $-0.30$ and $+0.03$, Holm $p=0.28$ and $0.56$).
\item \emph{Noise on one reader's weights.} We predicted that noise on the direct readout's weights alone would not produce counterweights. It moved the coupling to about zero, with 6 of 10 seeds negative, which failed the rule.
\item \emph{Denoising.} We predicted that counterweights trained by unit-specific noise would be stronger off the manifold of clean hidden states, and that a peer-reference fingerprint would detect them. Both failed, as did the proxy's validity check (Section~\ref{sec:denoise}).
\end{enumerate}
Two further predictions held as registered but rest on the unit-selection rule (Section~\ref{sec:selection}). A quantitative law for the strength of the opposition, drafted in three versions, was never frozen: network-blind baselines fit the arm medians as well as the law did, so it could not be tested.

\section{Discussion}
\paragraph{For interpretability practice.} In small transformers without dropout, a reading of ``self-repair'' from a head ablation mostly reflects the final LayerNorm. Reporting $\rho$ together with its split into $r_{\text{LN}}$ and $r_{\text{blocks}}$ costs one extra forward pass and separates rescaling from computation. Reporting $\kappa$ alone hides a relay behind a number near $-3$ and becomes unstable under dropout. Correlation and unnormalized coupling should be reported together, because a mean shift can make a block term look like a relay when it carries no input-specific response. A counterweight is not evidence of repair. Opposition ($C$, or a negative correlation) and protection ($K$) answered differently in our toy study and in the Pythia pilot, and only $K$, or a task metric, speaks to whether the output was preserved. Component selection must not depend on the downstream response that is being measured. In our case it biased every early round towards relays.

\paragraph{The open problem.} Pythia models trained without dropout carry block-level per-example counterweights on both tasks at 410M, and on induction already at 160M; the small models we trained without dropout carry none in the cells we tested. Something between the two settings produces them. Depth and task diversity at our scale do not; they produce relays. The Pythia measurements narrow the search without ending it: the counterweight is present at small doses, it strengthens with size, and within a run it often replaces an early relay. In induction the head's own perturbation is opposed more strongly than matched random ones. In IOI the comparison with random perturbations is inconclusive, and the difference between the head and its controls changes sign during training. Minibatch gradient noise is not it at our scale: in two-path networks, batches of 2, 16 and 256 all leave relays in every seed (ten seeds each, original selection rule; medians $+0.62$, $+0.53$, $+0.78$), whereas noise injected into the weights that produce the ablated layer, which every reader sees, gives counterweights in 8 of 10 seeds. Noise injected into the direct readout's weights alone moves the coupling to about zero (median $-0.01$, 6 of 10 seeds negative), which failed our preregistered rule. Remaining candidates include width and superposition, the diversity and scale of natural-language data, and training length. The toy mechanism of Section~\ref{sec:r29} gives a reason why the answer may not be a single ingredient: a shared perturbation leaves the split between paths free, and the split that training reaches depends on where it starts. Whether any training-time sharing is at work in Pythia is open. Our one probe of it, the pilot of Section~\ref{sec:r30}, found no selective opposition to training-like perturbations.

\paragraph{Limitations.} The networks we trained are small, their tasks synthetic, and our transformers cover a single training length. The Pythia evidence covers one model family up to 1.4B parameters, with ten runs per size only up to 410M, two tasks, and a random-perturbation control that establishes specificity only for induction at 410M. The two-path results use a scalar regression target. The direction of the sign rule follows from a first-order penalty argument, so its contribution lies in the shared-versus-independent dissociation, the dynamics and the decomposition rather than in the direction itself; the two-path networks have a single downstream path; we tested mask sharing in small transformers (Section~\ref{sec:tfm}), but the penalty and initialization manipulations remain untested there. The denoising account has one weak indirect test and failed its direct test. The early two-path rounds selected units by an outcome-dependent rule; Table~\ref{tab:selection} reports the listed arms under neutral selection, and we withdrew the statements that did not survive. The mechanism study of Section~\ref{sec:r29} covers one toy architecture, its opposition under shared noise alone is only intermediate (7/10), and its analytic penalties are first-order. The Pythia pilot of Section~\ref{sec:r30} is exploratory, uses Pile documents that Pythia was trained on, and failed a precision gate at its last checkpoint.

\section*{Reproducibility}
Code, protocols with their dates, raw per-seed results and the scripts that produce every figure and table are available at \url{https://github.com/mohamed-bal/relay-or-counterweight-paper}; the measurement library is at \url{https://github.com/mohamed-bal/relay-counterweight}. Tables in this paper are generated directly from the result files. In the public copies of the frozen files, reviewer names are replaced by labels and local paths are normalized; \texttt{registry/REDACTION.md} maps the SHA-256 of each frozen original to its public copy.

\bibliographystyle{plainnat}
\bibliography{references}

\begin{thebibliography}{36}
\providecommand{\natexlab}[1]{#1}
\providecommand{\url}[1]{\texttt{#1}}
\expandafter\ifx\csname urlstyle\endcsname\relax
  \providecommand{\doi}[1]{doi: #1}\else
  \providecommand{\doi}{doi: \begingroup \urlstyle{rm}\Url}\fi

\bibitem[xia(2026)]{xiaohan2026tfm}
Do tabular foundation models repair themselves?
\newblock \url{https://xiaohan2012.github.io/articles/tfm-self-repair/}, 2026.

\bibitem[Ahmad et~al.(2026)Ahmad, Seth, and Sankarapu]{ahmad2026dose}
Areeb Ahmad, Pratinav Seth, and Vinay~Kumar Sankarapu.
\newblock Every ablation is a dose: Counterweights and the semblance of
  self-repair.
\newblock \emph{arXiv preprint arXiv:2610.02173}, 2026.

\bibitem[Azulay et~al.(2021)Azulay, Moroshko, Nacson, Woodworth, Srebro,
  Globerson, and Soudry]{azulay2021initialization}
Shahar Azulay, Edward Moroshko, Mor~Shpigel Nacson, Blake~E. Woodworth, Nathan
  Srebro, Amir Globerson, and Daniel Soudry.
\newblock On the implicit bias of initialization shape: Beyond infinitesimal
  mirror descent.
\newblock In \emph{Proceedings of the 38th International Conference on Machine
  Learning}, volume 139 of \emph{Proceedings of Machine Learning Research},
  pages 468--477, 2021.

\bibitem[Barrett et~al.(2016)Barrett, Den{\`e}ve, and
  Machens]{barrett2016optimal}
David G.~T. Barrett, Sophie Den{\`e}ve, and Christian~K. Machens.
\newblock Optimal compensation for neuron loss.
\newblock \emph{eLife}, 5:\penalty0 e12454, 2016.

\bibitem[Biderman et~al.(2023)Biderman, Schoelkopf, Anthony, Bradley, O'Brien,
  Hallahan, Khan, Purohit, Prashanth, Raff, Skowron, Sutawika, and van~der
  Wal]{biderman2023pythia}
Stella Biderman, Hailey Schoelkopf, Quentin Anthony, Herbie Bradley, Kyle
  O'Brien, Eric Hallahan, Mohammad~Aflah Khan, Shivanshu Purohit, USVSN~Sai
  Prashanth, Edward Raff, Aviya Skowron, Lintang Sutawika, and Oskar van~der
  Wal.
\newblock Pythia: A suite for analyzing large language models across training
  and scaling.
\newblock In \emph{International Conference on Machine Learning}, 2023.

\bibitem[Bishop(1995)]{bishop1995noise}
Christopher~M. Bishop.
\newblock Training with noise is equivalent to {Tikhonov} regularization.
\newblock \emph{Neural Computation}, 7\penalty0 (1):\penalty0 108--116, 1995.

\bibitem[Chhabra et~al.(2025)Chhabra, Zhu, and
  Khalili]{chhabra2025neuroplasticity}
Vishnu~Kabir Chhabra, Ding Zhu, and Mohammad~Mahdi Khalili.
\newblock Neuroplasticity and corruption in model mechanisms: A case study of
  indirect object identification.
\newblock In \emph{Findings of the Association for Computational Linguistics:
  NAACL 2025}, 2025.

\bibitem[Dahiya and Blondin(2026)]{dahiya2026copying}
Tejas Dahiya and Cole Blondin.
\newblock Copying before suppression: What drives a below-chance dip during
  language model training?
\newblock \emph{arXiv preprint arXiv:2610.04119}, 2026.

\bibitem[Ferrao et~al.(2025)Ferrao, Pepper, Mikaelson, and
  Perez-Campanero~Antolin]{ferrao2025selfablating}
Jeremias Ferrao, Keenan Pepper, Luhan Mikaelson, and Natalia
  Perez-Campanero~Antolin.
\newblock Self-ablating transformers.
\newblock \emph{arXiv preprint arXiv:2505.00509}, 2025.

\bibitem[Ferreira~da Silva and Heimersheim(2026)]{ferreira2026feature}
Francisco Ferreira~da Silva and Stefan Heimersheim.
\newblock Evidence for feature-specific error correction in {LLMs}.
\newblock \emph{arXiv preprint arXiv:2606.24964}, 2026.

\bibitem[Gong et~al.(2026)]{gong2026coax}
Zhiren Gong et~al.
\newblock Conditional co-ablation: Recovering self-repair backups in
  transformer circuits.
\newblock \emph{arXiv preprint arXiv:2607.01940}, 2026.

\bibitem[Gupta et~al.(2026)]{gupta2026brittle}
Gupta et~al.
\newblock When bigger becomes brittle: Why compression hurts more as language
  models scale.
\newblock \emph{arXiv preprint arXiv:2611.07891}, 2026.

\bibitem[Gupta et~al.(2009)Gupta, Kling, Yilmaz, and Martinez]{gupta2009nse}
Hoshin~V. Gupta, Harald Kling, Koray~K. Yilmaz, and Guillermo~F. Martinez.
\newblock Decomposition of the mean squared error and {NSE} performance
  criteria: Implications for improving hydrological modelling.
\newblock \emph{Journal of Hydrology}, 377\penalty0 (1--2):\penalty0 80--91,
  2009.

\bibitem[{Haj Ahmed} and Bandarkar(2026)]{hajahmed2026moe}
{Haj Ahmed} and Bandarkar.
\newblock Do mixture-of-experts transformers repair routing errors?
\newblock \emph{arXiv preprint arXiv:2612.12529}, 2026.

\bibitem[Helmbold and Long(2017)]{helmbold2017surprising}
David~P. Helmbold and Philip~M. Long.
\newblock Surprising properties of dropout in deep networks.
\newblock In \emph{Proceedings of the 2017 Conference on Learning Theory},
  volume~65 of \emph{Proceedings of Machine Learning Research}, pages
  1123--1146, 2017.

\bibitem[Hinton et~al.(2012)Hinton, Srivastava, Krizhevsky, Sutskever, and
  Salakhutdinov]{hinton2012coadaptation}
Geoffrey~E. Hinton, Nitish Srivastava, Alex Krizhevsky, Ilya Sutskever, and
  Ruslan~R. Salakhutdinov.
\newblock Improving neural networks by preventing co-adaptation of feature
  detectors.
\newblock \emph{arXiv preprint arXiv:1207.0580}, 2012.

\bibitem[Judd and Munro(1992)]{judd1992unreliable}
Stephen Judd and Paul~W. Munro.
\newblock Nets with unreliable hidden nodes learn error-correcting codes.
\newblock In \emph{Advances in Neural Information Processing Systems 5}, 1992.

\bibitem[Kim and Lim(2026)]{kim2026functional}
JaeSeong Kim and KyungTae Lim.
\newblock Functional depth is learned: Isolating the computation that layers
  produce only together.
\newblock \emph{arXiv preprint arXiv:2611.27911}, 2026.

\bibitem[Loshchilov and Hutter(2019)]{loshchilov2019adamw}
Ilya Loshchilov and Frank Hutter.
\newblock Decoupled weight decay regularization.
\newblock In \emph{International Conference on Learning Representations}, 2019.

\bibitem[McGrath et~al.(2023)McGrath, Rahtz, Kram{\'a}r, Mikulik, and
  Legg]{mcgrath2023hydra}
Thomas McGrath, Matthew Rahtz, J{\'a}nos Kram{\'a}r, Vladimir Mikulik, and
  Shane Legg.
\newblock The hydra effect: Emergent self-repair in language model
  computations.
\newblock \emph{arXiv preprint arXiv:2307.15771}, 2023.

\bibitem[Murray and Edwards(1992)]{murray1992synaptic}
Alan~F. Murray and Peter~J. Edwards.
\newblock Synaptic weight noise during {MLP} learning enhances fault-tolerance,
  generalisation and learning trajectory.
\newblock In \emph{Advances in Neural Information Processing Systems 5}, 1992.

\bibitem[Pal et~al.(2020)Pal, Lane, Vidal, and Haeffele]{pal2020structured}
Ambar Pal, Connor Lane, Ren{\'e} Vidal, and Benjamin~D. Haeffele.
\newblock On the regularization properties of structured dropout.
\newblock In \emph{Proceedings of the IEEE/CVF Conference on Computer Vision
  and Pattern Recognition (CVPR)}, pages 7671--7679, 2020.

\bibitem[Patrawala et~al.(2026)Patrawala, Feng, Jones, and
  Steinhardt]{patrawala2026correct}
Arjun Patrawala, Jiahai Feng, Erik Jones, and Jacob Steinhardt.
\newblock {LLM} layers immediately correct each other.
\newblock \emph{arXiv preprint arXiv:2609.07876}, 2026.

\bibitem[Poole et~al.(2014)Poole, Sohl-Dickstein, and Ganguli]{poole2014noise}
Ben Poole, Jascha Sohl-Dickstein, and Surya Ganguli.
\newblock Analyzing noise in autoencoders and deep networks.
\newblock \emph{arXiv preprint arXiv:1406.1831}, 2014.

\bibitem[Rushing and Nanda(2024)]{rushing2024selfrepair}
Cody Rushing and Neel Nanda.
\newblock Explorations of self-repair in language models.
\newblock \emph{arXiv preprint arXiv:2402.15390}, 2024.

\bibitem[Shaikh et~al.(2026)Shaikh, Singh, Dsouza, and
  Shiromani]{shaikh2026linear}
Khalid Shaikh, Asmit~Kumar Singh, Rebecca~Christopher Dsouza, and Shikhar
  Shiromani.
\newblock Linear predictability of attention heads in large language models.
\newblock \emph{arXiv preprint arXiv:2603.13314}, 2026.

\bibitem[Shalova et~al.(2026)Shalova, Schlichting, and
  Peletier]{shalova2026singular}
Anna Shalova, Andr{\'e} Schlichting, and Mark Peletier.
\newblock Singular-limit analysis of gradient descent with noise injection.
\newblock \emph{Journal of Machine Learning Research}, 27\penalty0
  (146):\penalty0 1--56, 2026.

\bibitem[Srivastava et~al.(2014)Srivastava, Hinton, Krizhevsky, Sutskever, and
  Salakhutdinov]{srivastava2014dropout}
Nitish Srivastava, Geoffrey Hinton, Alex Krizhevsky, Ilya Sutskever, and Ruslan
  Salakhutdinov.
\newblock Dropout: A simple way to prevent neural networks from overfitting.
\newblock \emph{Journal of Machine Learning Research}, 15\penalty0
  (56):\penalty0 1929--1958, 2014.

\bibitem[Tao et~al.(2026)Tao, Cheng, and Xie]{tao2026bypass}
Shengye Tao, Yinzhu Cheng, and Haihua Xie.
\newblock Persistent depth ordering amid shifting block-bypass responses in
  language model pretraining.
\newblock \emph{arXiv preprint arXiv:2610.01165}, 2026.

\bibitem[van~der Wal et~al.(2025)]{vanderwal2025polypythias}
Oskar van~der Wal et~al.
\newblock Polypythias: Stability and outliers across fifty language model
  pre-training runs.
\newblock \emph{arXiv preprint arXiv:2503.09543}, 2025.

\bibitem[Vincent et~al.(2008)Vincent, Larochelle, Bengio, and
  Manzagol]{vincent2008denoising}
Pascal Vincent, Hugo Larochelle, Yoshua Bengio, and Pierre-Antoine Manzagol.
\newblock Extracting and composing robust features with denoising autoencoders.
\newblock In \emph{Proceedings of the 25th International Conference on Machine
  Learning}, 2008.

\bibitem[Wager et~al.(2013)Wager, Wang, and Liang]{wager2013dropout}
Stefan Wager, Sida Wang, and Percy Liang.
\newblock Dropout training as adaptive regularization.
\newblock In \emph{Advances in Neural Information Processing Systems}, 2013.

\bibitem[Wang et~al.(2023)Wang, Variengien, Conmy, Shlegeris, and
  Steinhardt]{wang2023ioi}
Kevin Wang, Alexandre Variengien, Arthur Conmy, Buck Shlegeris, and Jacob
  Steinhardt.
\newblock Interpretability in the wild: a circuit for indirect object
  identification in {GPT-2} small.
\newblock In \emph{International Conference on Learning Representations}, 2023.

\bibitem[Wei et~al.(2020)Wei, Kakade, and Ma]{wei2020dropout}
Colin Wei, Sham Kakade, and Tengyu Ma.
\newblock The implicit and explicit regularization effects of dropout.
\newblock \emph{arXiv preprint arXiv:2002.12915}, 2020.

\bibitem[{Within Noise}(2026)]{withinnoise2026trophic}
{Within Noise}.
\newblock Trophic cascades in a transformer.
\newblock Within Noise blog,
  \url{https://withinnoise.dev/blog/posts/transformer-trophic-cascades/}, 2026.
\newblock Published 24 September 2026; byline not shown on page.

\bibitem[Zhou et~al.(2020)Zhou, Ge, Xu, Wei, and Zhou]{zhou2020drophead}
Wangchunshu Zhou, Tao Ge, Ke~Xu, Furu Wei, and Ming Zhou.
\newblock Scheduled {DropHead}: A regularization method for transformer models.
\newblock In \emph{Findings of the Association for Computational Linguistics:
  EMNLP 2020}, pages 1971--1980, 2020.

\end{thebibliography}

\appendix
\section{Proofs}
\label{app:proofs}
\begin{proof}[Proof of Proposition~\ref{prop:kappa}]
$E[(d+r)^2]=E[d^2]+2E[dr]+E[r^2]$, so $\kappa=1-E[(d+r)^2]/E[d^2]=-(2E[dr]+E[r^2])/E[d^2]$. Substituting $r=d$ gives $-3$, $r=-d$ gives $1$ and $r=0$ gives $0$. Since $E[(d+r)^2]\ge0$, $\kappa\le1$, with equality only if $d+r=0$ almost surely.
\end{proof}

\section{The LayerNorm term}
\label{app:ln}
Write the final residual stream after ablation as $x'$ and the clean one as $x$. With statistics frozen, the normalized vector is $z_f=(x'-\mu(x))/\sigma(x)$; with statistics recomputed it is $z_\ell=(x'-\mu(x'))/\sigma(x')$. For a readout $y=u^\top(\gamma\odot z+\beta)$,
\[
r_{\text{LN}}=u^\top[\gamma\odot(z_\ell-z_f)]
=\Big(\tfrac{\sigma(x)}{\sigma(x')}-1\Big)\,u^\top(\gamma\odot z_f)\;-\;\frac{\mu(x')-\mu(x)}{\sigma(x')}\,u^\top\gamma .
\]
Here $x'$ is the final residual stream immediately after the ablation with the downstream writes frozen, and $\sigma$ includes the normalization's $\varepsilon$; the additive $\beta$ cancels. If the ablation lowers $\sigma$, the bias-free frozen projection $u^\top(\gamma\odot z_f)$ has the sign opposite to $d$, and the mean term is smaller in magnitude than the scale term, then $r_{\text{LN}}$ opposes $d$.

\section{Experimental details}
\label{app:details}
\paragraph{Two-path networks.} Inputs $x\sim\mathcal{N}(0,I_8)$; teacher $y^\ast=a^\top\tanh(Wx)$ with $W\in\mathbb{R}^{4\times8}$ scaled by $0.8$ and fixed seed. 4096 training points; minibatches of 16 drawn with replacement; Adam, learning rate $3\times10^{-3}$, 3200 steps. Selection on 4000 fresh inputs, means on 8000, evaluation on 8000. Dropout uses inverted scaling. Label noise is fresh Gaussian noise added to each minibatch target. The L1 arm adds $10^{-3}\cdot16\cdot E|h_1|$ to the loss.
\paragraph{Transformers.} Pre-LN blocks with causal attention, GELU MLP, learned positional embeddings initialized at scale $0.02$, untied unembedding without bias. Batches of 64 sequences; Adam, learning rate $10^{-3}$, 2000 steps. Head means are computed per position over 256 independent sequences; selection on 256 and evaluation on 512 further sequences. DropHead scales surviving heads by $1/(1-p)$.
\paragraph{Statistics.} Per-seed statistics are medians (transformers) or means (two-path networks) over the four selected components, as fixed in each protocol. Independent arms are compared with Mann--Whitney tests on per-seed statistics, two-sided unless a protocol fixed one side, computed with SciPy's default method. The R29 study uses per-seed paired decision rules (Section~\ref{sec:r29}). The Pythia rounds use one-sided Wilcoxon signed-rank tests over runs, Spearman correlations with permutation $p$-values for size trends, and Holm correction within the families named in the text. Section~\ref{sec:denoise} uses sign tests within arm and a Spearman correlation over 40 networks. No correction for multiple comparisons is applied to exploratory tests, which are labelled as such.

\section{Calibration table}
\begin{table}[h]
\centering
\small
\begin{tabular}{lrrrr}
\toprule
Constructed network & $\alpha=0.25$ & $0.5$ & $0.75$ & $1.0$ \\
\midrule
Counterweight ($r=-d$) & -1.0000 & -1.0000 & -1.0000 & -1.0000 \\
Relay ($r=d$) & +1.0000 & +1.0000 & +1.0000 & +1.0000 \\
No pathway & +0.0000 & +0.0000 & +0.0000 & +0.0000 \\
\bottomrule
\end{tabular}
\caption{Calibration of $\rho$ on constructed networks across ablation doses $\alpha$.}
\label{tab:cal}
\end{table}

\section{Preregistered hypotheses}
\label{app:ledger}
{\small
\begin{longtable}{>{\raggedright\arraybackslash}p{1.1cm}>{\raggedright\arraybackslash}p{8.4cm}>{\raggedright\arraybackslash}p{3.8cm}}
\caption{Every preregistered prediction tested for this paper, in the order it was tested.}\label{tab:ledger}\\
\toprule
ID & Preregistered prediction & Outcome \\
\midrule
\endfirsthead
\toprule
ID & Preregistered prediction & Outcome \\
\midrule
\endhead
\bottomrule
\endlastfoot
P0 & Second-order expansion reproduces the dropout excess loss within 15\% & Failed (44\%) \\
P1 & Coupling falls monotonically with dropout rate & Failed \\
P2 & Opposition follows the dropped layer & Failed (decoupling) \\
H1 & Dropout on $h_1$: counterweight in $\ge8/10$, no noise: relay in $\ge8/10$ & Supported (10/10, 10/10) \\
H2 & Label noise produces counterweights & Failed (null) \\
H3 & Noise with dropout's moments suffices & Supported (10/10) \\
H4 & Noise on $h_2$ leaves the coupling unchanged & Failed (stronger relay) \\
H5 & Endogenous ReLU sparsity acts as dropout & Failed \\
D & Opposition grows with predictability of the unit under noise & Supported, weak \\
T1 & Transformers without dropout: LN term $<0$ and block term $>0$ in $\ge7/8$ & Supported (8/8, 8/8) \\
T2 & Both DropHead and residual dropout lower the block term & Failed (DropHead only) \\
T3 & Without LayerNorm the total readout is a relay & Failed ($\rho\approx0$) \\
U1 & Depth lowers the block coupling & Failed (opposite) \\
U2 & Task diversity lowers the block coupling & Failed \\
U3 & Some cell shows block-level counterweights & Failed \\
H17.1 & Pythia IOI: joint top-3 mean compensation $>0$ at 160M and 410M, LN share $<0.25$ at 410M & Supported (replicated) \\
H17.2 & Pythia-410M IOI: per-example block counterweight & Supported (8/9) \\
H17.3 & $\rho_{\text{blocks}}$ falls with model size & Supported (both tasks) \\
H17.4 & Block term falls over training and starts as a relay & IOI supported; induction in part \\
H17.5 & LayerNorm share falls with model size & Failed \\
H18.1 & Pythia-410M: block counterweight present at dose $0.03$ & Supported (both tasks) \\
H18.2 & Pythia-410M: $\Lambda=b(0.03)/b(1)\in[0.5,2]$ (linear) & Supported (1.25, 0.92) \\
H18c.1 & Pythia-410M: block counterweight specific to the head against norm-matched random perturbations, both tasks & Induction supported ($-0.33$); IOI not shown \\
H23.1 & Dropout on $h_1$: the shared mask is needed; independent masks for the two paths give $\le5/10$ counterweights & Supported (9/10 vs 0/10) \\
H23.2 & Same for multiplicative noise & Supported (9/10 vs 0/10) \\
H24.1 & Transformers: DropHead lowers the block term only with one mask for the direct readout and later sublayers & Supported ($p=0.007$) \\
H24.2 & Same against one mask per reader & Supported ($p=1.2\times10^{-4}$) \\
H25.1 & Batch 2 does not make two-path networks counterweights (expectation) & Held (0/10; no shift) \\
H25.2 & Weight noise upstream of the layer gives counterweights; noise on one reader's weights does not & Failed (direct-readout noise 6/10 near zero) \\
H26.2 & Rank-2 shared noise gives fewer counterweights than unit-specific noise & Supported as registered (3/10 vs 10/10); not robust to neutral selection \\
H26.3 & Same for rank-1 shared noise & Supported as registered (3/10 vs 10/10); not robust to neutral selection \\
H28.1 & Unit-specific noise: peer-reference fingerprint $Q\ge0.3$ in $\ge9/10$ & Failed (5/10) \\
H28.2 & Opposition stronger off the clean manifold than along it & Failed (5/10; $\gamma_N=0.97$, $\gamma_T=1.02$) \\
H28.3 & The fingerprint tracks the exact manifold contrast across networks & Failed (Spearman 0.30 over 40 networks, $p=0.062$) \\
H28.4 & Peer gain $>0$ (expected not reliable) & Not reliable, as expected (5/10) \\
H29.1 & Sharing more oppositional than independent draws & Supported (10/10, fit comparable) \\
H29.2a & Analytic sum penalty alone gives opposition; adding the difference penalty removes it & Supported (10/10, fit comparable) \\
H29.2b & Equal initial split at fixed function removes opposition & Supported (10/10 paired, fit comparable; 7/10 change sign) \\
H29.2c & Difference penalty removes opposition, sum penalty keeps it (linear) & Supported (10/10); fit unresolved (6/10) \\
H29.2d & Same with a tanh branch & Supported (10/10, fit comparable) \\
H29.3 & Linear shared noise usually gives a counterweight & Intermediate (7/10); sequence stops \\
H29.4 & Shared noise protects the output, $K>0$ (expected not) & Not supported, as expected (3/10; exploratory after the stop) \\
\end{longtable}
}

\end{document}